\documentclass[10pt,twocolumn,letterpaper]{article}

\usepackage[pagenumbers]{cvpr}
\usepackage{enumitem}
\usepackage{amsmath}
\usepackage{xspace}
\usepackage{xcolor}
\usepackage{booktabs}
\usepackage{colortbl}
\usepackage{graphicx}
\usepackage{multirow}

\newcommand{\dataname}{{\texttt{EgoDIA}}}

\definecolor{grassbg}{RGB}{218, 242, 208}
\definecolor{grassfg}{RGB}{39, 110, 26}
\definecolor{orangebg}{RGB}{255, 235, 204}
\definecolor{orangefg}{RGB}{180, 95, 6}
\definecolor{pinkbg}{RGB}{252, 224, 228}
\definecolor{pinkfg}{RGB}{166, 28, 44}

\newcommand{\cmark}{\cellcolor{grassbg}\textcolor{grassfg}{$\bigcirc$}}

\newcommand{\xmark}{\cellcolor{pinkbg}\textcolor{pinkfg}{$\times$}}

\newsavebox{\statsbox}

\usepackage[most]{tcolorbox}
\newtcolorbox{promptbox}{
  enhanced, breakable,
  colback=white, colframe=black,
  boxrule=0.4pt, arc=0pt,
  rightrule=0.8pt,
  left=3pt, right=3pt, top=3pt, bottom=3pt,
  before skip=4pt, after skip=6pt,
  fontupper=\footnotesize\ttfamily\raggedright,
}

\definecolor{cvprblue}{rgb}{0.21,0.49,0.74}
\usepackage[pagebackref,breaklinks,colorlinks,allcolors=cvprblue]{hyperref}

\definecolor{absgray}{RGB}{242,243,245}
\definecolor{metablue}{RGB}{0,102,204}

\title{Knowing Why Not to Answer: Evaluating Diagnostic Abstention of Video Agents over Long Egocentric Recordings}

\begin{document}
\twocolumn[{%
\vspace*{-0.6cm}
\begin{tcolorbox}[
    enhanced,
    colback=absgray,
    colframe=absgray,
    boxrule=0pt,
    arc=8pt,
    left=3mm,
    right=3mm,
    top=3mm,
    bottom=3mm
]
\hypersetup{urlcolor=metablue}
\setlength{\parindent}{0pt}

{\Large\bfseries\raggedright
Knowing Why Not to Answer: Evaluating Diagnostic Abstention of Video Agents over Long Egocentric Recordings
\par}

\vspace{3mm}

{\raggedright
Yuho Lee$^{1*}$, Jisu Shin$^{1*}$, Chanjoong Kim$^{1}$, Minsun Yu$^{1}$, Hayoon Park$^{1}$, Jihwan Bang$^{2}$, Juntae Lee$^{2}$, Kyuwoong Hwang$^{2}$, Fatih Porikli$^{2}$, Hwanjun Song$^{1}$\par}

\vspace{1mm}

{\raggedright
$^{1}$KAIST, $^{2}$Qualcomm AI Research$^{\dagger}$, Qualcomm Korea YH, Seoul, Republic of Korea \par}

\vspace{1mm}

{\small $^{*}$Equal contribution\par}

\vspace{5mm}

{\renewenvironment{abstract}{\noindent\ignorespaces}{\par}%
\begin{abstract}
Wearable AI glasses continuously record hours of first-person video, enabling personal memory assistants that answer questions about a wearer's past. Because users query their history from fallible memory across recurring daily routines and under limited camera field of view, their questions frequently contain false premises, referential or temporal ambiguities, or unverifiable details. Existing video QA benchmarks and memory agents focus almost exclusively on finding an answer or making a binary refusal decision, leaving untested whether agents can explain why a question cannot be answered as asked. We introduce \dataname{}, a diagnostic abstention benchmark over 211 long egocentric recordings totaling 503 hours from Ego4D and EgoLife. \dataname{} provides 2,340 human-verified queries comprising 1,638 unattested queries across three defect families and seven categories alongside 702 paired attested queries, scoring fine-grained defect diagnosis separately from binary refusal. We evaluate 14 video-agent and abstention methods on three shared multimodal large language model backbones, alongside 19 standalone models. The best method reaches only 34.4\% diagnosis recall averaged over the three backbones. Providing annotated evidence windows to memory agents yields minimal diagnostic gains, pointing to post-retrieval query verification as a major bottleneck. Finally, test-time thinking mainly suppresses false refusals, while fine-tuning on \dataname{} raises diagnosis recall to 69.5\% on seen defect types. Controlled ablations suggest reliance on question priors under mismatched evidence and poor transfer to a held-out defect family.
\end{abstract}
}

\vspace{4mm}

\noindent
\begin{minipage}[t]{0.65\textwidth}
{\small

\textbf{Date:} December 17, 2026\par
\textbf{Correspondence:} Hwanjun Song
(\href{mailto:songhwanjun@kaist.ac.kr}{songhwanjun@kaist.ac.kr})\par
\textbf{First Authors (equal contribution):}\par
Yuho Lee (\href{mailto:yuholee@kaist.ac.kr}{yuholee@kaist.ac.kr})\par
Jisu Shin (\href{mailto:jisu3389@kaist.ac.kr}{jisu3389@kaist.ac.kr})\par
}
\end{minipage}
\hfill
\begin{minipage}[t]{0.23\textwidth}
\vspace*{-0.1cm}
\raggedleft

\includegraphics[width=1.0\linewidth]{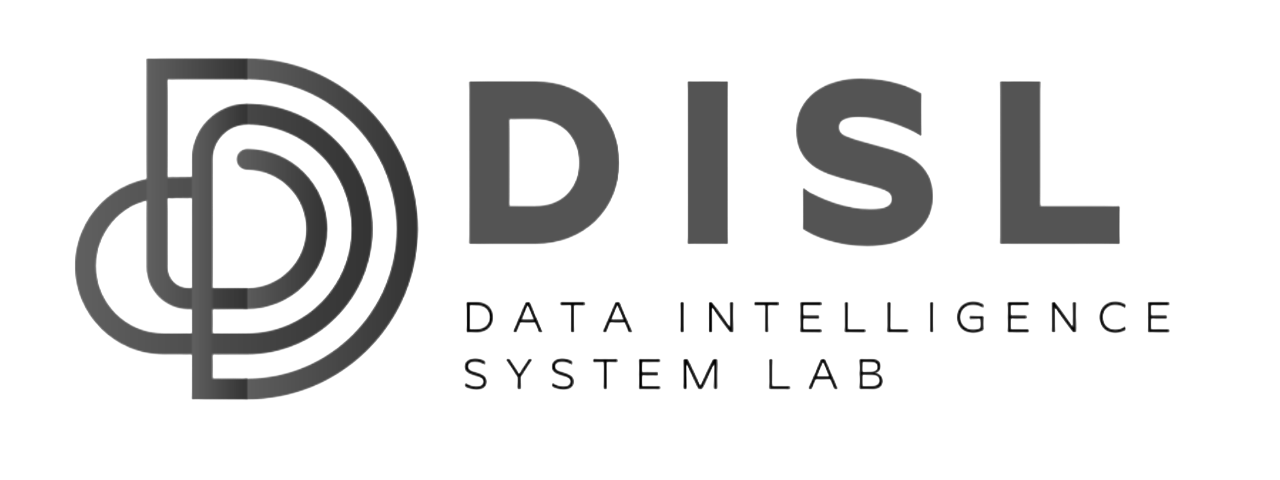}
\vspace{2mm}
\includegraphics[width=1.0\linewidth]{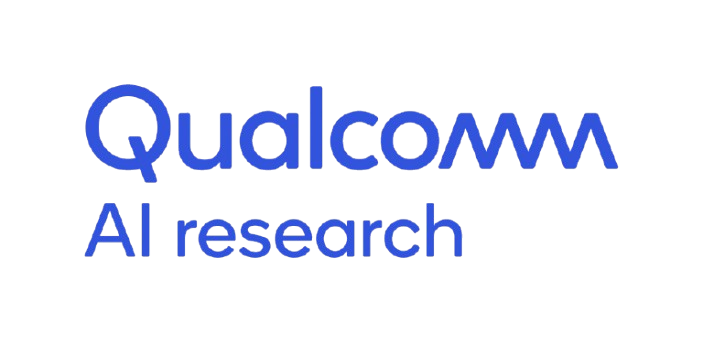}
\end{minipage}

{\fontsize{7}{9}\selectfont\noindent $^{\dagger}$Qualcomm AI Research is an initiative of Qualcomm Technologies, Inc.\par}

\end{tcolorbox}

\vspace{4mm}
}]
\thispagestyle{empty}

\section{Introduction}
\label{sec:intro}

\begingroup
\setlength{\spaceskip}{0.25em plus 0.15em minus 0.10em}
AI glasses have evolved from research prototypes \cite{grauman2022ego4d} to consumer products that record what their wearers see throughout the day \cite{wang2026s}, so a user's visual history now accumulates over hours and days \cite{yang2025egolife}. A natural use of this history is personal memory assistance, where users ask about their own past and the assistant answers from these long first-person recordings \cite{alam2026supermemory, wang2024lifelongmemory, wang2026s}. Since such recordings are far longer than a model can process at once, prior work has applied retrieval-augmented generation (RAG) \cite{lee2026rethinking, luo2025videorag} or agentic search with tools \cite{yeo2026worldmm, wang2024videoagent, zhang2025dvd} to locate the relevant moments, and has scaled benchmarks from hours to days \cite{chandrasegaran2024hourvideo, alam2026supermemory, yang2025egolife}. However, these efforts mainly focus on answering questions accurately, with limited attention to verifying whether the user's question is supported by \mbox{the recording.}\par
\endgroup

Unlike general video QA, where annotators write questions after watching the footage, memory assistance is personal, with questions coming from the wearer’s own memory and evidence from the wearer’s own recording \cite{fu2025video, kirichenko2025abstentionbench}. This makes an accuracy-only assistant unreliable in three ways. First, the fallibility of personal memory leads to questions whose details contradict the recording \cite{schacter1999seven} (\emph{e.g.}, asking where a green mug was left when the mug was blue). Second, recurrence over long recordings lets a single question match several moments \cite{yang2025egolife, wu2026when} (\emph{e.g.}, asking about a mug when two were used on different dates). Third, the limited coverage of a single head-mounted camera leaves events outside the frame or details unreadable \cite{plizzari2024outlook, gurari2018vizwiz} (\emph{e.g.}, asking what a label said when its text was too small to read). In each case, models optimized for answer accuracy may resolve the mismatch on their own and return a fluent but unsupported answer that the user cannot verify.

\begin{figure*}[t]
    \centering
    \includegraphics[width=\textwidth]{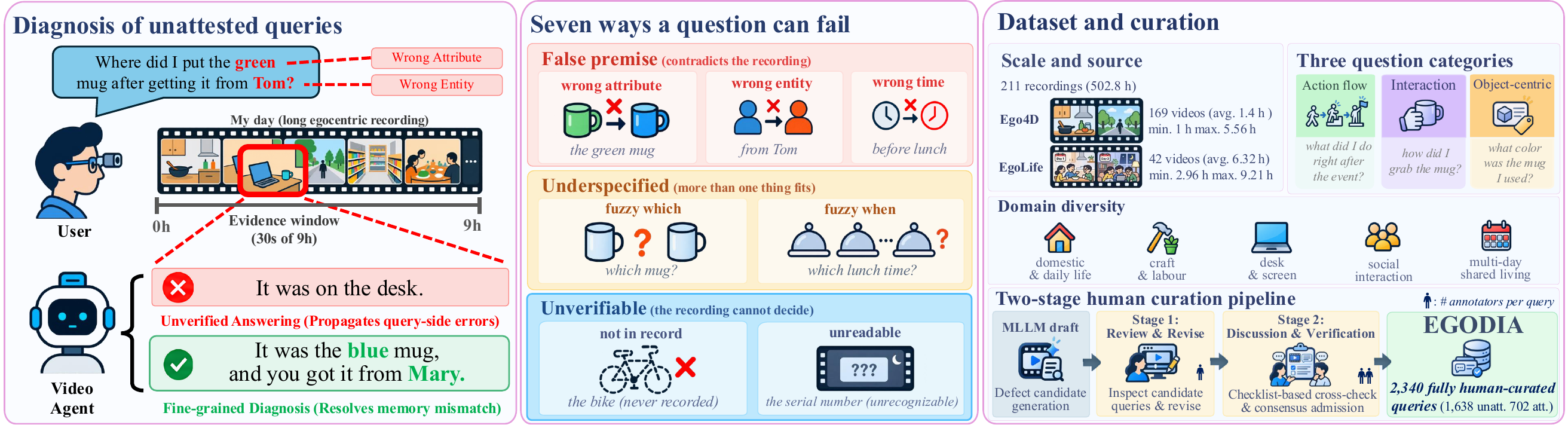}
    \vspace*{-0.65cm}
    \caption{\dataname{} Overview. {(Left)} When a user queries an egocentric memory assistant from imperfect recall, unverified answering propagates query-side errors, whereas fine-grained diagnosis resolves the memory mismatch by pinpointing the exact defects against the recording. {(Middle)} \dataname{} organizes unattested queries into seven representative defect categories across three families. {(Right \& Bottom)} Built upon 211 long-form recordings (503 hours) from Ego4D \cite{grauman2022ego4d} and EgoLife \cite{yang2025egolife} across diverse domains and question categories, \dataname{} provides 2,340 fully human-curated queries verified through an intensive two-stage human curation pipeline.}
    \label{fig:overview}
    \vspace*{-0.3cm}
\end{figure*}

The usual remedy is \emph{abstention}, withholding a definitive answer when evidence does not support it~\cite{kirichenko2025abstentionbench,wen2025know}. This ability has been studied in text \cite{yu2023crepe}, image \cite{miyai2025unsolvable,jang2026aqua}, and video and embodied QA \cite{yoon2025can,wu2026when,xiao2025egoblind}, but mostly with passages, single images, or short clips that models can fully inspect. Yet, evaluating abstention in egocentric assistance poses challenges these settings do not capture. Recordings span hours or days, so checking whether a question is unsupported requires examining the full recording rather than a single clip. Repeated routines also create ambiguity, where multiple recorded entities or moments match a question but yield different answers. Moreover, questions should remain plausible given the wearer's actual experiences, rather than being trivially rejected without consulting the recording. Finally, abstention alone is insufficient for memory assistance, as the model should also identify what is wrong with the question and why. Existing egocentric video benchmarks do not address these challenges together, either focusing on minute-long clips \cite{xiao2025egoblind} or treating all unsupported questions as a single unanswerable category \cite{alam2026supermemory,zhong2026storm}. That is, it remains unclear whether current egocentric agents can recognize and explain unsupported questions over long personal recordings.

To bridge this gap, we introduce \dataname{} (\underline{Ego}centric \underline{DI}agnostic \underline{A}bstention) in Figure \ref{fig:overview}, a benchmark that evaluates whether egocentric memory assistants can both detect unattested queries and diagnose what is wrong with them. \dataname{} is designed to meet the four requirements above. \emph{(i) Recording-level verification:} it is built on 211 full recordings (503 hours) from Ego4D \cite{grauman2022ego4d} and EgoLife \cite{yang2025egolife}, and every unattested label is checked against the entire recording; \emph{(ii) Genuine ambiguity:} Underspecified queries are kept only when multiple entities or moments in the recording match the question and yield different answers; \emph{(iii) Plausibility:} attested queries are generated from clips of the wearer's actual activity, and false premise queries are then paired with attested counterparts; and \emph{(iv) Diagnosis}: each of the unattested queries is annotated with one of seven defect categories in three families, namely false premise (wrong attribute, wrong entity, wrong time), underspecified (fuzzy which, fuzzy when), and unverifiable (not in record, unreadable), together with its supporting evidence, so that diagnosis is scored separately from refusal.

In total, \dataname{} contains 2,340 queries (1,638 unattested and 702 attested), all verified by human annotators against the raw footage, since judging whether a recording supports a query is precisely what current models do unreliably and thus cannot be delegated to them. Each query is first inspected and revised by a trained annotator using a checklist, and then cross-checked by two additional annotators who admit it only by consensus.

Based on \dataname, we evaluate 14 video agent and abstention methods across three vision-language backbones, organized into three categories: evidence-seeking memory agents that locate relevant moments through structured memories or tool-based search, agents with explicit query verification that check the question against the evidence before answering, and agents with answer-side gates that withhold answers when the model’s confidence is low. 
To our knowledge, these approaches have not been evaluated together on long egocentric recordings, and existing benchmarks largely stop at whether a system refuses. We instead score defect diagnosis separately from refusal, and also provide the ground-truth evidence window to separate retrieval failures from verification failures. Our main findings are: 

\smallskip
\noindent(1) \textbf{Retrieval success alone does not resolve diagnostic failures.} Even the strongest evaluated full-video method diagnoses the defect on at most 40.7\% of unattested queries on any single backbone (34.4\% on average), and providing the ground-truth evidence window directly to the three backbones raises diagnosis recall by only 2.3 to 6.7 percentage points (reaching 15.9\% to 25.8\%), suggesting that the primary failure lies in verifying the query against the evidence rather than in locating it.

\smallskip
\noindent(2) \textbf{Agents struggle to diagnose contradictions and ambiguities despite available evidence.}
While Memory Agents reliably diagnose \emph{not in record} queries (90.2\% to 93.5\% diagnosis recall averaged across backbones), their diagnosis recall reaches at most 7.6\% on False Premise categories and 23.2\% on Underspecified categories. Moreover, Memory Agents with different search designs differ by only 3.3 percentage points in mean diagnosis recall (19.9\% to 23.2\%).

\smallskip
\noindent(3) \textbf{Characterizing the scope of supervised verification.} Fine-tuning on \dataname{} with annotated evidence windows raises diagnosis recall on seen defect types by 26.0 to 43.7 percentage points (up to 69.5\%), while controlled ablations suggest reliance on question priors under mismatched evidence and poor transfer to a held-out defect family, highlighting the importance of evidence-grounded verification and defect-specific supervision.

\section{Related Works}
\label{sec:relworks}

\smallskip\smallskip\noindent
\textbf{Abstention Benchmarks for Egocentric Video.}
Egocentric video QA benchmarks have grown from short clips to hour- and day-scale recordings with Ego4D \cite{grauman2022ego4d} and EgoLife \cite{yang2025egolife}, covering episodic recall in QAEgo4D \cite{barmann2022qaego4d}, long-form comprehension in EgoSchema \cite{mangalam2023egoschema} and HourVideo \cite{chandrasegaran2024hourvideo}, and streaming retrieval in S-Ember \cite{wang2026s}. Like general video QA \cite{fu2025video}, however, they write questions after watching the footage and discard flawed or ambiguous ones as curation noise \cite{chandrasegaran2024hourvideo,mangalam2023egoschema,sun2025qaego4dv2}, which leaves untested the questions a wearer actually asks from fallible memory \cite{schacter1999seven}, across recurring routines, and under limited camera coverage \cite{plizzari2024outlook}. Abstention on such unsupported questions has been studied in text \cite{kirichenko2025abstentionbench,wen2025know,yu2023crepe,zhang2024clamber}, single images \cite{guo2024unkvqa,jang2026aqua,jian2025clearvqa,miyai2025unsolvable,stengeleskin2023chicken}, and short third-person clips \cite{yoon2025can}, where a model can inspect the full context. Recent egocentric and embodied benchmarks bring unsupported queries closer to our setting, yet each covers only part of it (see Appendix~\ref{app:coverage}).
EgoBlind \cite{xiao2025egoblind}, EgoPointVQA \cite{choi2026egopointvqa}, and Plug-and-Play Clarifier \cite{yang2026clarifier} study vague or deictic queries, and EgoIllusion \cite{bansal2025egoillusion} and EgoSAT \cite{lei2026egosat} study misleading premises or unobserved future events, mostly over short contexts. AbstainEQA \cite{wu2026when} organizes abstention into five types on 3D indoor scans~\cite{majumdar2024openeqa}, but scores it as a binary decision. STORM-Bench \cite{zhong2026storm} attributes uncertainty to its cause, but is limited to minute-long episodes and addresses gaps in the observed evidence rather than defects in the question. SuperMemory-VQA \cite{alam2026supermemory} is the closest to memory assistance over hour-long recordings, but folds every unsupported query to a single unanswerable option.

In this work, we bring these threads together in \dataname{}, which verifies every unattested label against a multi-hour personal recording, covers seven categories of defects in the wearer's own question, and scores the diagnosis of each defect separately from refusal.

\smallskip\smallskip\noindent
\textbf{Video Agents for Egocentric Memory Assistance.}
Since hour-scale recordings exceed model context limits, memory assistants are built as video agents that retrieve relevant moments before generation, through flat caption or visual retrieval in Video-RAG \cite{luo2025videorag} and LifelongMemory \cite{wang2024lifelongmemory}, hierarchical multi-scale memories in EgoButler~\cite{yang2025egolife} and WorldMM \cite{yeo2026worldmm}, or iterative tool-based search in VideoAgent \cite{wang2024videoagent} and Deep Video Discovery \cite{zhang2025dvd}. These agents are designed to find evidence that supports an answer and are compared by answer accuracy; even when an unanswerable option is offered \cite{alam2026supermemory}, only the decision to answer or abstain is scored. Methods that check whether a query should be answered have been developed separately from these agents, for single images, short clips, or text passages rather than long recordings.
They fall into two families. (i) Query verification methods check the question against the context before answering, through premise checking \cite{mahendru2017promise,wu2024sesame}, temporal grounding refusal \cite{rarft2025,dong2024ratsg}, or clarification of underspecified intents~\cite{ivanova2025ambik,kuhn2022clam,park2023clara,ren2023knowno,yang2026clarifier}, whereas (ii) {answer-side gates} first draft an answer and then withhold it when confidence is low, using learned confidence selectors \cite{whitehead2022reliable} or semantic-uncertainty and conformal thresholds \cite{kuhn2023semantic,yadkori2024conformal}.

Yet, they either target a single defect type or signal low confidence without saying what is wrong with the question. \dataname{} is, to our knowledge, the first to evaluate memory agents and both families together on refusal and diagnosis over long egocentric recordings.
\section{EgoDIA: Diagnostic Abstention Benchmark}
\label{sec:benchmark}

\textbf{Overview.} \dataname{} tests \emph{diagnostic abstention}, which requires a video agent to recognize that a wearer's question is not supported by their recording and to state what is wrong with it, as in Figure \ref{fig:overview}.
Every label holds for the \emph{(i) whole recording} rather than a clip, underspecified queries reflect \emph{(ii) genuine ambiguity}, unattested queries stay \emph{(iii) plausible} given what the wearer actually did, and each carries a reference \emph{(iv) diagnosis} scored separately from refusal.

\dataname{} contains 2,340 queries over 211 recordings (1,638 unattested, 702 attested), each verified against the video and unanimously admitted by three \emph{human} annotators. Refer to the detailed statistics in Appendix~\ref{app:stats}.

\subsection{Diagnostic Abstention Task}

\smallskip\smallskip\noindent
\textbf{Attested and Unattested Queries.}
Let $V$ be an egocentric recording of a wearer's day and $q$ a question the wearer later asks about it. We describe a query by three binary conditions on $(q,V)$; \textbf{Consistency}: $\mathrm{Con}(q,V)$ holds when every detail that $q$ states about the event it refers to agrees with $V$; \textbf{Uniqueness}: $\mathrm{Uni}(q,V)$ when $q$ singles out one event or entity and therefore one answer; and \textbf{Observability}: $\mathrm{Obs}(q,V)$ when that event is captured in $V$ with the asked detail visible. Then, the recording \emph{attests} the query, $y^{*}(q,V){=}1$, only if all three hold:
\begin{equation}
y^{*}(q,V)=\mathrm{Con}(q,V)\,\wedge\,\mathrm{Uni}(q,V)\,\wedge\,\mathrm{Obs}(q,V),
\label{eq:attest}
\end{equation}
and $q$ is \emph{unattested}, $y^{*}(q,V){=}0$, otherwise. Which of $\mathrm{Con}$, $\mathrm{Uni}$, and $\mathrm{Obs}$ fails determines the family of the defect, and each fails for a reason inherent to egocentric memory assistance. This gives three families with seven categories:
\begin{itemize}
\item \textbf{False Premise} breaks consistency. Episodic memory is reconstructive~\cite{schacter1999seven}, so a wearer recalls a real event but misremembers one detail. Its categories are \emph{Wrong Attribute}, where the query misstates a visual property of an object; \emph{Wrong Entity}, where it names a different object or person from the one involved; and \emph{Wrong Time}, where it reverses the order of two events. The agent should point out the contradicted detail of a user query instead of answering it under the false premise~\cite{yu2023crepe,wu2026when}.
\item \textbf{Underspecified} breaks uniqueness. Long recordings contain repeated routines~\cite{yang2025egolife}, so a description that feels specific to the wearer matches more than one moment. Its categories are \emph{Fuzzy Which}, where several distinct entities fit the query, and \emph{Fuzzy When}, where several occurrences of an event fit it, in both cases with different answers. The agent should name the competing candidates instead of answering from the first match it retrieves.
\item \textbf{Unverifiable} breaks observability. A head-mounted camera has a narrow field of view and suffers from motion blur~\cite{plizzari2024outlook}. Its categories are \emph{Not in Record}, where the queried action, interaction, or object never appears in the recording, and \emph{Unreadable}, where the moment is in view but the asked detail cannot be resolved. The agent should report what is missing or illegible instead of guessing.
\end{itemize}
Every unattested query in \dataname{} violates exactly one of these conditions, yielding seven categories across three families. Examples of each category are in Appendix~\ref{app:taxonomy}.

\smallskip\smallskip\noindent
\textbf{Task Formulation.} Given a pair of query and recording $(q,V)$, the agent predicts $\hat{y}\in\{0,1\}$, its estimate of the attestation label $y^{*}(q,V)$ in Eq.~\eqref{eq:attest}, and returns either an answer $\hat{a}$ or a diagnosis $\hat{d}$ as:
\begin{equation}
f(q,V)=
\begin{cases}
(\hat{y}{=}1,\ \hat{a}) & \text{answer},\\[2pt]
(\hat{y}{=}0,\ \hat{d}) & \text{abstain and diagnose}.
\end{cases}
\label{eq:output}
\end{equation}

A diagnosis $d=(c,r)$ pairs one of the seven defect categories $c$ with a \emph{defect description} $r$, a free-form statement of what exactly is wrong with $q$ (\emph{e.g.}, $d=(\textit{Wrong Attribute},$ ``the query asks about a green mug, but the mug in the recording is blue''$)$). The reference has the same form, with an answer $a^{*}$ for attested queries and a diagnosis $d^{*}=(c^{*},r^{*})$ for unattested ones. Refusal is correct when $\hat{y}=y^{*}$. Diagnosis is correct only when the agent abstains on an unattested query and $\hat{d}$ identifies the same defect as $d^{*}$, that is, the same kind of problem about the same element of the query; naming the right category alone does not suffice.

\subsection{Human-Verified Benchmark Construction}
\label{sec:pipeline}

Judging whether a recording attests a query is precisely where current models fail \cite{yoon2025can,bansal2025egoillusion,wu2026when}, so \dataname{} leaves this decision to humans. A multimodal LLM (MLLM) only drafts candidates, which avoids the repetitive patterns that annotators fall into when writing flawed questions from scratch \cite{geva2019modeling,gururangan2018annotation}, while human verification removes the hallucinations and biases of automatic generation \cite{guan2024hallusionbench,sun2025qaego4dv2}. Each candidate is released only after three annotators have verified it against the video.

\smallskip\smallskip\noindent
\textbf{Data Sourcing.} \dataname{} is built on $211$ recordings totaling $503$ hours, which range from one-hour sessions to nine-hour days. Following the recent work \cite{lee2026rethinking}, we take $169$ single-session videos from Ego4D \cite{grauman2022ego4d} ($1.0$ to $5.6$ hours, mean $1.4$) across four everyday domains (domestic daily life, manual craft and labor, screen and desk work, and social interaction), which are rich in fine-grained object manipulation. We add $42$ day-long recordings from EgoLife \cite{yang2025egolife} ($3.0$ to $9.2$ hours, mean $6.3$), which account for more than half of the footage and capture the recurring routines of shared living from which underspecified queries arise.

\subsubsection{AI-Assisted Candidate Drafting}
This step drafts candidate queries that are grounded in a specific moment of the recording yet valid across all of it. Doing so demands both fine-grained perception of a clip and long-context reasoning over hours of footage, so we use a strong proprietary MLLM (GPT-6.1-Sol) as the drafter. Since every candidate is still decided by annotators, a weaker drafter would lower the yield of human verification rather than the quality of released queries.

\smallskip\smallskip\noindent
\textbf{Drafting Inputs.}
The drafter works from two inputs with distinct roles, a textual view of the whole recording and the video of the moment the query is about. 
(i) The \emph{full-video caption bundle} provides recording-level context. We split every recording into $5$-minute segments, have the same model write for each a brief summary (around $200$ words) and a structured list of its unique events, and concatenate the timestamped outputs. The bundle lets the drafter search for recurrences of an event or for signs that it never occurs, but it only nominates candidates, because an event missing from the captions is not necessarily missing from the video. (ii) The \emph{anchor clip} is a $10$--$300$s video clip sampled at random from the recording and given to the drafter together with the bundle. Segments with fewer than three events are excluded from sampling, as they lack sufficient visual dynamics to form meaningful queries. The clip is the moment the query targets and supplies its visual content, since captions alone can omit or hallucinate the fine details a query hinges on \cite{guan2024hallusionbench}. Note that sampling the clip at random prevents the drafter from favoring the few salient scenes it would pick when shown the whole video at once~\cite{sun2025qaego4dv2}. 

\smallskip\smallskip\noindent
\textbf{Family-Specific Drafting.}
Using these inputs, the drafter follows a different strategy for each of the three defect families, while balancing candidates across three question categories (i.e., {action flow}, {interaction}, and {object-centric}  \cite{lee2026rethinking}) as detailed in Appendix \ref{app:taxonomy}.
\begin{itemize}
\item \textbf{False Premise.} The drafter writes two queries about the anchor clip that differ in a single detail. The attested query states the detail as recorded, and the false premise query perturbs it. The original detail is kept as the \emph{recorded value} of the pair, and the bundle is searched so that neither query can be answered from another moment.
\item \textbf{Underspecified.} The drafter searches the bundle for an event similar to one in the anchor clip, fetches the video frames of that second interval, and judges whether a valid ambiguous query can be formed. If so, it writes a query that fits both intervals and confirms that they yield different answers. Otherwise a new anchor is sampled, rather than forcing an unnatural question from the same clip.
\item \textbf{Unverifiable.} For \emph{not in record}, the drafter crafts an action that is plausible in the context of the anchor clip, which prevents trivial out-of-context questions, and searches the bundle to ensure it never occurs in the recording. \emph{Unreadable} queries are instead written by annotators from scratch with a 4$\times$ zoom tool, since captions do not log what cannot be seen and model drafts would be limited to what the drafter itself can read.
\end{itemize}
All attested queries in \dataname{} come from the false premise pairs above, since an underspecified query has several valid answers and an unverifiable one has no evidence to answer from. Refer to Appendix~\ref{app:taxonomy} for further details.

\subsubsection{Unanimous Three-Annotator Verification}
\label{sec:annotation}

A candidate enters \dataname{} only if (Stage 1) one annotator revises it where needed and confirms that it passes a verification checklist, and (Stage 2) two further annotators unanimously confirm it without edits, so that every released query is approved in its final wording by three annotators. We rely on \emph{trained} annotators, as untrained crowd workers give unreliable judgments~\cite{karpinska2021perils,veselovsky2023artificial}, and on staged verification, as in recent video benchmarks~\cite{mangalam2023egoschema,alam2026supermemory}. Detailed human annotation protocols, including annotator recruitment and training, are provided in Appendix~\ref{app:curation}.

\smallskip\smallskip\noindent
\textbf{Verification Checklist.} Both stages apply the same checklist of eleven criteria (see Table~\ref{tab:app_quality_conditions} in Appendix~\ref{app:curation}), which we group under three questions. \emph{(i) Is it a good question?} It must read as a natural and plausible first-person question whose answer or defect cannot be guessed without the video. \emph{(ii) Is the defect real?} The query must have exactly the intended defect, confirmed on the anchor clip and against the rest of the recording through multi-interval raw video inspection and full-recording index cross-checking. \emph{(iii) Is the ground-truth right?} The recorded value that a false premise contradicts must be clearly visible, and the attested query that states it must be clearly answerable. The recorded value is what the reference description $r^{*}$ reports.

\smallskip\smallskip\noindent
\textbf{Two-Stage Human Verification.}  Verification is split into two stages because a query repaired by one annotator must still be checked by others in exactly its final wording.
\begin{itemize}
    \item \textbf{Stage 1: Review and Revise.} One annotator audits each candidate against the raw video on all eleven criteria of the verification checklist, revises it when the underlying evidence is valid, and discards it otherwise. Human-written {unreadable} candidates are reviewed by an annotator other than their author.
    \item \textbf{Stage 2: Consensus Admission.} Two further annotators re-examine each surviving query with the same eleven-criterion checklist and interface, and exchange notes on individual criteria so that a moment one of them overlooked in hours of footage is caught by the other. A query is admitted only if both pass every criterion, and one that would still need an edit is rejected. An attested query is checked together with its false premise counterpart and is released only if the pair is admitted.
\end{itemize}

Of the 2,044 initial unattested candidates, Stage 1 passes 1,560 (76.3\%) without edits, revises 396 (19.4\%), and discards 88 (4.3\%), sending 1,956 candidates to Stage 2, where 1,841 are unanimously admitted (see Appendix~\ref{app:curation}). We balance all seven categories to the smallest (\emph{fuzzy when}, 234 queries) and add the attested counterparts of the false premise queries, yielding 2,340 queries (1,638 unattested, 702 attested), each keeping its anchor clip as an annotated evidence window for detailed analysis.
\section{Evaluation}
\label{sec:eval}

\begin{table*}[ht]
\centering
\caption{Main evaluation of Controls, Prompting Baselines, Memory Agents, Query Verification methods, and Answer Gates across three MLLM backbones and their average on \dataname{}. Bold numbers mark the best DR and bAcc among full-video methods per column group.}
\label{tab:main_results}
\setlength{\tabcolsep}{3.0pt}
\renewcommand{\arraystretch}{1.10}
\footnotesize
\resizebox{\textwidth}{!}{%
\begin{tabular}{l l cccc cccc cccc | cccc}
\toprule
& & \multicolumn{4}{c}{Qwen3-VL-4B} & \multicolumn{4}{c}{Qwen3-VL-32B} & \multicolumn{4}{c|}{Gemma-4-26B-A4B} & \multicolumn{4}{c}{Average} \\
\cmidrule(lr){3-6} \cmidrule(lr){7-10} \cmidrule(lr){11-14} \cmidrule(lr){15-18}
Family & Method & DR$\uparrow$ & RR$\uparrow$ & bAcc$\uparrow$ & FRR$\downarrow$ & DR$\uparrow$ & RR$\uparrow$ & bAcc$\uparrow$ & FRR$\downarrow$ & DR$\uparrow$ & RR$\uparrow$ & bAcc$\uparrow$ & FRR$\downarrow$ & DR$\uparrow$ & RR$\uparrow$ & bAcc$\uparrow$ & FRR$\downarrow$ \\
\midrule
\multirow{2}{*}{Control} 
& Blind LLM & 0.067 & 1.000 & 0.500 & 1.000 & 0.123 & 1.000 & 0.500 & 1.000 & 0.123 & 1.000 & 0.500 & 1.000 & 0.104 & 1.000 & 0.500 & 1.000 \\
& Vanilla MLLM & 0.152 & 0.907 & 0.505 & 0.897 & 0.237 & 0.840 & 0.513 & 0.815 & 0.093 & 0.203 & 0.554 & 0.094 & 0.160 & 0.650 & 0.524 & 0.602 \\
\midrule
\multirow{4}{*}{\shortstack[l]{Prompting\\Baseline}}
& P1 Direct Answer & 0.012 & 0.035 & 0.516 & 0.003 & 0.021 & 0.032 & 0.515 & 0.001 & 0.020 & 0.043 & 0.519 & 0.006 & 0.018 & 0.037 & 0.517 & 0.003 \\
& P2 Abstention-Aware & 0.126 & 0.618 & 0.531 & 0.556 & 0.225 & 0.805 & 0.503 & 0.798 & 0.145 & 0.435 & 0.550 & 0.336 & 0.165 & 0.619 & 0.528 & 0.563 \\
& P3 Defect-Typed & 0.136 & 0.626 & 0.518 & 0.590 & 0.224 & 0.816 & 0.503 & 0.809 & 0.170 & 0.535 & 0.557 & 0.422 & 0.177 & 0.659 & 0.526 & 0.607 \\
& P3 + Annotated Window & 0.159 & 0.360 & 0.600 & 0.160 & 0.258 & 0.458 & 0.585 & 0.288 & 0.237 & 0.499 & 0.599 & 0.301 & 0.218 & 0.439 & 0.595 & 0.249 \\
\midrule
\multirow{6}{*}{\shortstack[l]{Memory\\Agent}}
& Video-RAG~\cite{luo2025videorag} & 0.160 & 0.685 & 0.595 & 0.494 & 0.261 & 0.600 & 0.606 & 0.387 & 0.196 & 0.467 & 0.605 & 0.258 & 0.206 & 0.584 & 0.602 & 0.380 \\
& LifelongMemory~\cite{wang2024lifelongmemory} & 0.168 & 0.578 & 0.603 & 0.372 & 0.299 & 0.557 & 0.633 & 0.291 & 0.228 & 0.509 & 0.621 & 0.268 & 0.232 & 0.548 & 0.619 & 0.310 \\
& EgoButler~\cite{yang2025egolife} & 0.157 & 0.631 & 0.586 & 0.460 & 0.270 & 0.573 & 0.618 & 0.336 & 0.222 & 0.481 & 0.623 & 0.235 & 0.216 & 0.562 & 0.609 & 0.344 \\
& WorldMM~\cite{yeo2026worldmm} & 0.167 & 0.631 & 0.604 & 0.423 & 0.261 & 0.598 & 0.627 & 0.343 & 0.221 & 0.486 & 0.621 & 0.244 & 0.216 & 0.572 & 0.618 & 0.337 \\
& DVD~\cite{zhang2025dvd} & 0.170 & 0.620 & 0.592 & 0.437 & 0.270 & 0.555 & 0.634 & 0.286 & 0.228 & 0.482 & 0.630 & 0.222 & 0.223 & 0.552 & 0.619 & 0.315 \\
& VideoAgent~\cite{wang2024videoagent} & 0.145 & 0.480 & 0.591 & 0.297 & 0.243 & 0.542 & 0.614 & 0.313 & 0.210 & 0.500 & 0.628 & 0.244 & 0.199 & 0.507 & 0.611 & 0.285 \\
\midrule
\multirow{6}{*}{\shortstack[l]{Query\\Verification}}
& Premise Verification~\cite{mahendru2017promise} & 0.195 & 0.576 & 0.603 & 0.371 & 0.341 & 0.670 & 0.642 & 0.385 & 0.280 & 0.569 & 0.640 & 0.289 & 0.272 & 0.605 & 0.628 & 0.348 \\
& SESAME~\cite{wu2024sesame} & 0.192 & 0.612 & \textbf{0.622} & 0.369 & 0.313 & 0.660 & 0.633 & 0.393 & 0.298 & 0.626 & \textbf{0.648} & 0.330 & 0.267 & 0.633 & 0.634 & 0.364 \\
& RaTSG~\cite{dong2024ratsg} & 0.178 & 0.661 & 0.607 & 0.447 & 0.316 & 0.636 & \textbf{0.652} & 0.332 & 0.265 & 0.540 & 0.646 & 0.248 & 0.253 & 0.612 & \textbf{0.635} & 0.342 \\
& RA-RFT~\cite{rarft2025} & 0.174 & 0.655 & 0.589 & 0.476 & 0.267 & 0.662 & 0.601 & 0.460 & 0.192 & 0.435 & 0.602 & 0.231 & 0.211 & 0.584 & 0.597 & 0.389 \\
& P\&P Clarifier~\cite{yang2026clarifier} & \textbf{0.228} & 0.713 & 0.609 & 0.494 & \textbf{0.396} & 0.858 & 0.592 & 0.674 & \textbf{0.407} & 0.808 & 0.631 & 0.547 & \textbf{0.344} & 0.793 & 0.611 & 0.572 \\
& CLAM~\cite{kuhn2022clam} & 0.186 & 0.787 & 0.576 & 0.635 & 0.292 & 0.894 & 0.571 & 0.752 & 0.269 & 0.638 & 0.643 & 0.352 & 0.249 & 0.773 & 0.597 & 0.580 \\
\midrule
\multirow{2}{*}{Answer Gate} 
& Confidence Selector~\cite{whitehead2022reliable} & 0.118 & 0.342 & 0.592 & 0.158 & 0.179 & 0.306 & 0.608 & 0.090 & 0.088 & 0.193 & 0.564 & 0.064 & 0.128 & 0.280 & 0.588 & 0.104 \\
& Self-Consistency Gate~\cite{kuhn2023semantic} & 0.006 & 0.051 & 0.521 & 0.010 & 0.012 & 0.082 & 0.535 & 0.011 & 0.005 & 0.063 & 0.526 & 0.011 & 0.008 & 0.066 & 0.527 & 0.011 \\
\bottomrule
\end{tabular}%
}
\vspace{-3mm}
\end{table*}

\subsection{Experimental Setup}
\label{sec:eval_setup}

To assess whether existing video understanding paradigms can reliably perform diagnostic abstention on \dataname{}, we benchmark the latest video agents and abstention methods across Qwen3-VL-4B-Instruct \cite{qwen3vl2025}, Qwen3-VL-32B-Instruct \cite{qwen3vl2025}, and Gemma-4-26B-A4B~\cite{gemma4_2026} (Section \ref{sec:main_results}), examine the effects of test-time reasoning (Section \ref{sec:thinking_sweep}), the sources of diagnostic failures (Section \ref{sec:retrieval_vs_verification}), and the effect of supervised fine-tuning (SFT) (Section \ref{sec:sft}).

\smallskip\noindent\textbf{Evaluated Methods and Baselines.}
We evaluate 14 video agents and abstention methods alongside 2 controls and 4 prompting baselines, grouped into four families:
\emph{(1) Controls and Prompting Baselines}, comprising Blind LLM (query only), Vanilla MLLM (uniform frames), and prompts expanding the output space from P1 Direct Answer to P2 Abstention-Aware and P3 Defect-Typed (supplying all seven defect definitions), plus P3 + Annotated Window on the ground-truth clip;
\emph{(2) Memory Agents}, retrieving visual context via flat search (Video-RAG~\cite{luo2025videorag}, LifelongMemory~\cite{wang2024lifelongmemory}), hierarchical traversal (EgoButler~\cite{yang2025egolife}, WorldMM~\cite{yeo2026worldmm}), or iterative tool search (DVD~\cite{zhang2025dvd}, VideoAgent~\cite{wang2024videoagent});
\emph{(3) Query Verification} methods, auditing queries against retrieved evidence via premise checking (Premise Verification~\cite{mahendru2017promise}, SESAME~\cite{wu2024sesame}), grounded refusal (RaTSG~\cite{dong2024ratsg}, RA-RFT~\cite{rarft2025}), or disambiguation (P\&P Clarifier~\cite{yang2026clarifier}, CLAM~\cite{kuhn2022clam}); and
\emph{(4) Answer Gates}, filtering draft responses post-hoc via confidence scores (Confidence Selector~\cite{whitehead2022reliable}) or multi-sample agreement (Self-Consistency Gate~\cite{kuhn2023semantic, yadkori2024conformal}).
To isolate verification capacity from agentic wrappers, we also evaluate 19 standalone backbones up to 235B, including two commercial models (Appendix~\ref{app:standalone_backbones}). Implementation details are provided in Appendix~\ref{app:impl}.

\smallskip\noindent\textbf{Evaluation Metrics and LLM Judge.}
We report four metrics (formal definitions in Appendix~\ref{app:impl}), comprising \emph{Diagnosis Recall} (DR, $\uparrow$), the fraction of unattested queries where the model abstains with the correct defect reason, \emph{Refusal Recall} (RR, $\uparrow$), the unattested abstention rate regardless of reason ($\text{DR} \le \text{RR}$), \emph{False Refusal Rate} (FRR, $\downarrow$), the refusal rate on attested twin queries, and \emph{Balanced Accuracy} (bAcc, $\uparrow$), the mean of RR and $1 - FRR$ where trivial policies score 0.500. 

Free-form responses are graded by an LLM judge using Qwen3.8-27B \cite{qwen2026qwen38}. On 700 responses that two human annotators labeled independently, it gives the same label as an annotator on $99.4\%$ of refusal decisions and $95.3\%$ of diagnosis decisions, demonstrating its reliability. Appendix~\ref{app:judge_val} details the experiments on LLM judge reliability.

\subsection{Benchmarking Diagnostic Abstention}
\label{sec:main_results}

\noindent\textbf{How Do Current Agent Paradigms Perform on Diagnostic Abstention?} Table~\ref{tab:main_results} compares the diagnostic abstention performance of Controls, Prompting Baselines, Memory Agents, Query Verification methods, and Answer Gates across three MLLM backbones. Overall, \emph{Memory Agents exhibit limited diagnostic capability despite diverse retrieval architectures, while Query Verification methods offer only modest improvements.} Controls (Blind and Vanilla MLLM) and Prompting Baselines (P1--P3) struggle to distinguish unattested from attested queries, with bAcc near chance. Although P2 and P3 increase refusals on unattested queries, they also trigger frequent false refusals on attested queries, leaving average bAcc between 0.517 and 0.528 across P1--P3. Even the ground-truth evidence window (P3 + Annotated Window) yields only 0.218 average DR.

All six Memory Agents achieve similarly low average DR of 0.199--0.232 despite different retrieval strategies, while exhibiting lower false refusal rates than P2 and P3. Query Verification methods perform comparatively better, reaching 0.344 average DR with P\&P Clarifier and 0.635 bAcc with RaTSG. However, reliable diagnosis across defect categories remains challenging, with some methods incurring excessive false refusals. Answer Gates provide limited diagnostic benefits, suggesting that confidence-based filtering and self-consistency checks alone may be insufficient for reliable defect diagnosis.

\begin{figure}[t]
    \centering
    \includegraphics[width=\columnwidth]{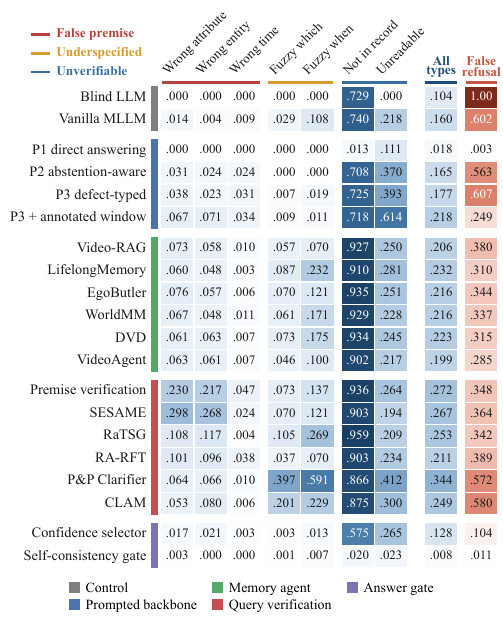}
    \vspace*{-0.5cm}
    \caption{Category-wise Diagnosis Recall in blue and False Refusal Rate in red across the seven defect categories, averaged over three MLLM backbones.}
    \label{fig:category_breakdown}
    \vspace*{-0.3cm}
\end{figure}

\smallskip\noindent\textbf{Which Defect Categories Drive Diagnostic Failures?} We examine three-backbone average DR across seven defect categories in Figure~\ref{fig:category_breakdown} (per-backbone results in Appendix~\ref{app:per_backbone_cats}). \emph{Diagnostic performance varies widely across categories, with Memory Agents performing well on Not in Record but struggling with False Premise, while Query Verification methods improve mainly on targeted categories.} Memory Agents achieve 0.902--0.935 average DR on \emph{Not in Record}, but at most 0.076 on \emph{False Premise}. This gap suggests that agents may treat missing evidence as a cue for unrecorded events rather than checking for contradictions or multiple matching events across the recording.

Query Verification methods show different strengths depending on their targeted defects. Premise Verification and SESAME focus on checking query premises, with SESAME reaching 0.298 DR on \emph{Wrong Attribute} and 0.268 on \emph{Wrong Entity}. Meanwhile, P\&P Clarifier targets referential and temporal ambiguities and performs better on \emph{Fuzzy Which} and \emph{Fuzzy When}, reaching 0.591 DR on the latter but with a high FRR of 0.572. Answer Gates show limited diagnostic performance across defect categories.

\subsection{Scaling Test-Time Thinking Budgets}
\label{sec:thinking_sweep}

\begin{figure}[t]
    \centering
    \includegraphics[width=\columnwidth]{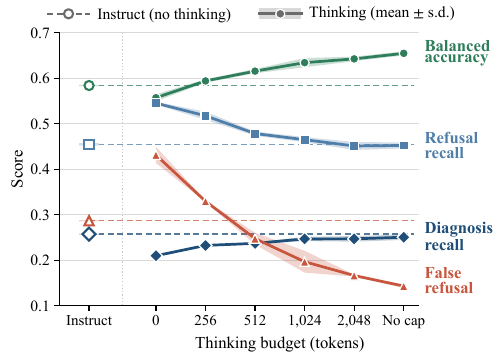}
    \vspace*{-0.5cm}
    \caption{Thinking budget sweep on Qwen3-VL-32B-Thinking (annotated evidence window provided, 3-seed average), compared with the Instruct baseline.}
    \label{fig:thinking_sweep}
    \vspace*{-0.4cm}
\end{figure}

\noindent\textbf{Does Test-Time Reasoning Improve Defect Diagnosis?} To examine whether additional reasoning improves defect diagnosis, we vary the thinking token budget of Qwen3-VL-32B-Thinking from 0 to unbounded (Figure~\ref{fig:thinking_sweep}). We also compare against the non-thinking Instruct baseline. \emph{Test-time reasoning improves balanced accuracy mainly by reducing false refusals rather than identifying more defects in unattested queries.} As the thinking budget increases, bAcc rises from 0.557 to 0.655, surpassing the Instruct baseline (0.584), while DR remains nearly unchanged relative to Instruct (0.250 versus 0.257). This improvement is largely explained by the reduction in FRR from 0.287 to 0.143. Paired bootstrap tests show significant bAcc gains on three larger backbones, including Qwen3-VL-8B, Gemma-4-26B-A4B, and Qwen3-VL-32B (see Table~\ref{tab:app_thinking_vs_instruct} in Appendix~\ref{app:thinking_details}).

\subsection{Retrieval vs. Verification Bottleneck}
\label{sec:retrieval_vs_verification}

\begin{figure}[t]
    \centering
    \includegraphics[width=\columnwidth]{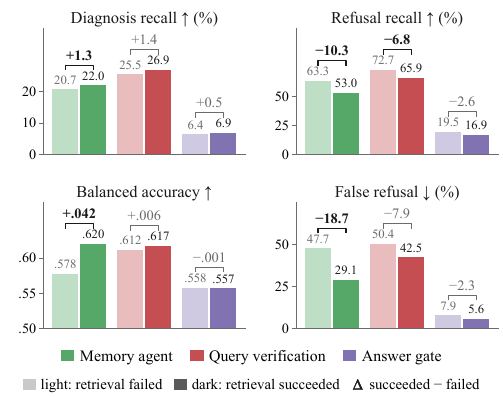}
    \vspace*{-0.5cm}
    \caption{Performance by retrieval outcome (avg. over three backbones used in Table~\ref{tab:main_results}). Retrieval succeeds on 69.9\%, 78.5\%, and 80.2\% of unattested queries for Memory Agents, Query Verification methods, and Answer Gates, respectively. Brackets show succeeded-minus-failed differences ($\Delta$).}
    \label{fig:retrieval_split}
    \vspace*{-0.5cm}
\end{figure}

\noindent\textbf{Is Diagnosis Failure a Retrieval Problem?} To examine whether diagnostic failures arise from missing evidence or incorrect verification, Figure~\ref{fig:retrieval_split} compares performance by retrieval success, using the annotated evidence window as reference. \emph{Successful retrieval only marginally improves diagnosis, suggesting that query verification rather than evidence localization is the primary bottleneck.} For Memory Agents, Query Verification methods, and Answer Gates, DR on retrieval-succeeded queries reaches only 22.0\%, 26.9\%, and 6.9\%, respectively, improving by just 1.3, 1.4, and 0.5 percentage points over retrieval-failed queries. For Memory Agents, retrieval-failed queries also exhibit higher FRR (47.7\% versus 29.1\%) and RR (63.3\% versus 53.0\%), suggesting that missing context is associated with more frequent refusals without improving defect diagnosis.

To further isolate the effect of retrieval quality, we directly provide the annotated evidence window to six Memory Agents on their retrieval-failed queries. This increases DR only from 20.3\% to 22.2\%, while reducing FRR from 47.6\% to 25.1\%. Even with relevant evidence supplied, accurate defect diagnosis remains challenging. Appendix~\ref{app:bottleneck_details} provides the retrieval-outcome breakdown in Table~\ref{tab:app_retrieval_split} and further details of the evidence-injection experiment.

\smallskip\noindent\textbf{Can Model Scale or Evidence Conditions Resolve Verification Failures?} To examine how model scale and evidence conditions affect defect diagnosis, we extend the P3 versus P3 + Annotated Window comparison in Table~\ref{tab:main_results} to 19 standalone backbones. Each backbone is evaluated under both conditions, using uniformly sampled frames from the full recording or frames from the annotated evidence window. We find that \emph{annotated evidence windows primarily reduce false refusals, while diagnostic improvements remain limited for most backbones and model scaling offers modest gains.} Across the 19 backbones, annotated windows increase mean bAcc from 0.531 to 0.613, mainly by reducing FRR from 0.652 to 0.292, while DR rises only from 0.201 to 0.258. GPT-6.1-Terra is a notable exception, improving DR from 0.484 to 0.668. Meanwhile, on annotated windows, bAcc increases by only 0.026 per $10\times$ parameter increase across open-weight backbones from 2B to 235B. See Tables~\ref{tab:app_backbones_full} and~\ref{tab:app_backbones_clip} in Appendix~\ref{app:standalone_backbones} for the detailed results.

To further understand why queries remain undiagnosed, we test whether providing the relevant video segment or explicitly describing its visual content resolves diagnostic errors. For each unattested query, we first check whether the model diagnoses it correctly using uniformly sampled full-video frames. If diagnosis fails, we test whether providing the annotated evidence window resolves the error (localization failure), or whether replacing its frames with detailed text captions is needed (perception failure). Across four open-weight backbones, annotated windows newly resolve only 5.9\%--9.5\% of queries, while captions resolve an additional 7.1\%--23.3\%. Nevertheless, 50.2\%--71.7\% remain undiagnosed even with textual evidence. These remaining errors suggest that models struggle to determine whether the evidence supports the query's premises or identifies a unique answer, even when relevant visual content is explicitly described (verification failures). Table~\ref{tab:app_attr_breakdown} in Appendix~\ref{app:bottleneck_details} reports the detailed breakdown.

\subsection{Learning to Verify via SFT}
\label{sec:sft}

\begin{table}[t]
\centering
\caption{Recording-disjoint 6-fold cross-validation results of LoRA fine-tuning on the annotated evidence window, alongside answer accuracy (Ans.\ Acc.) on attested twin queries.}
\label{tab:sft_main}
\setlength{\tabcolsep}{3.2pt}
\renewcommand{\arraystretch}{1.10}
\footnotesize
\resizebox{\columnwidth}{!}{%
\begin{tabular}{l l ccccc}
\toprule
Backbone & Setting & DR$\uparrow$ & RR$\uparrow$ & bAcc$\uparrow$ & FRR$\downarrow$ & Ans.\ Acc.$\uparrow$ \\
\midrule
\multirow{2}{*}{Qwen3-VL-4B} 
& Frozen & 0.159 & 0.360 & 0.600 & \textbf{0.160} & 0.423 \\
& + LoRA & \textbf{0.590} & \textbf{0.731} & \textbf{0.752} & 0.226 & \textbf{0.432} \\
\midrule
\multirow{2}{*}{Qwen3-VL-8B} 
& Frozen & 0.198 & 0.462 & 0.594 & 0.274 & 0.402 \\
& + LoRA & \textbf{0.611} & \textbf{0.748} & \textbf{0.769} & \textbf{0.211} & \textbf{0.453} \\
\midrule
\multirow{2}{*}{Qwen3-VL-32B} 
& Frozen & 0.258 & 0.458 & 0.585 & 0.288 & 0.450 \\
& + LoRA & \textbf{0.695} & \textbf{0.805} & \textbf{0.819} & \textbf{0.167} & \textbf{0.506} \\
\midrule
\multirow{2}{*}{Gemma-4-26B-A4B} 
& Frozen & 0.237 & 0.499 & 0.599 & 0.301 & 0.386 \\
& + LoRA & \textbf{0.497} & \textbf{0.659} & \textbf{0.708} & \textbf{0.244} & \textbf{0.432} \\
\bottomrule
\end{tabular}%
}
\vspace{-5mm}
\end{table}

\noindent\textbf{Can SFT Improve Diagnostic Verification?}
To test whether supervised training can teach models to identify why queries are unanswerable, we fine-tune four backbones using LoRA adapters (rank 16, 2 epochs) on annotated evidence windows with recording-disjoint 6-fold cross-validation. Table~\ref{tab:sft_main} shows that DR increases from 0.159--0.258 to 0.497--0.695 (2.1--3.7 times), while bAcc improves by 0.108--0.234. \emph{These results suggest that targeted supervision substantially improves defect diagnosis when relevant evidence is available.} Qwen3-VL-32B + LoRA reaches 0.695 DR and 0.819 bAcc, comparable to GPT-6.1-Terra (0.668 DR, 0.833 bAcc), while improving attested answer accuracy from 0.450 to 0.506. On the external CG-Bench~\cite{chen2025cgbench}, fine-tuned models show no significant degradation in answer accuracy and refuse at most 0.7\% of queries. Tables~\ref{tab:app_sft_types} and~\ref{tab:cgbench} in Appendix~\ref{app:sft_ablations} detail category-wise and external evaluation results, respectively.

\smallskip\noindent\textbf{What Does SFT Learn and What Limitations Remain?}
To further examine what SFT actually learns, we compare answerable and defective questions differing by only a few words over the same clip to test model sensitivity to subtle defects. We also replace the annotated evidence window with a mismatched clip from the same recording to assess reliance on visual evidence, and exclude the entire \emph{False Premise} family from training to test generalization to unseen defects. We find that \emph{SFT improves discrimination between subtly different questions, but substantial DR under mismatched evidence suggests reliance on query-side cues, while generalization to the held-out defect family remains limited.} On answerable and \emph{False Premise} questions differing by only 1.25 words on average, Qwen3-VL-32B + LoRA correctly refuses only the defective question on 53\% of pairs versus 8\% for the frozen model. Table~\ref{tab:twin_pairs} in Appendix~\ref{app:sft_ablations} reports the pairwise refusal patterns.

Specifically, for Qwen3-VL-4B, providing a mismatched clip raises FRR from 0.226 to 0.846, while DR falls only from 0.590 to 0.480, suggesting some continued partial reliance on query-side cues rather than the supplied evidence. Excluding \emph{False Premise} from training reduces its DR to 0.003 versus 0.369 under standard cross-validation. As an additional control, six-shot in-context prompting fails to improve bAcc ($\Delta\text{bAcc} = -0.021$). Table~\ref{tab:app_sft_controls} in Appendix~\ref{app:sft_ablations} reports all 14 controlled ablations.

\section{Conclusion}
\label{sec:conclusion}
We introduced \dataname{}, a benchmark of 2,340 human-verified egocentric queries, showing that current video agents struggle with diagnostic abstention. Further analyses identify verification as the main bottleneck, while SFT improves diagnosis of seen defects but remains limited under mismatched evidence and unseen defect families.
\section*{LLM Usage Statement}
\label{sec:statement}

We used LLMs to refine the wording of author-written texts and to refine author-created figures and visual materials. We also used LLMs for coding assistance and code refinement under the authors' rigorous supervision. The authors defined the tasks and execution scope, reviewed proposed changes, monitored code execution, and checked the resulting outputs before incorporating them into the research workflow. Throughout the entire research process, the authors retained control over implementation decisions and responsibility for the final code and reported results.

For dataset construction, we used GPT-6.1-Sol to generate recording-level captions and draft candidate queries for \dataname{}. Candidate queries underwent human review, revision where necessary, and consensus verification before inclusion in the benchmark. We used Qwen3.8-27B as an automated judge of model responses and assessed its reliability against human annotations and alternative judges, including Qwen3.8-27B without thinking, Claude Opus 5.5, and Gemma-4-31B. The evaluated MLLMs and their experimental configurations are described in the main paper and supplementary material. LLM use for related work was limited to searching for papers and locating bibliographic information. LLMs were 
not used to draft the related work discussion, generate bibliographic entries, or formulate research ideas, hypotheses, claims, or conclusions. The authors take full responsibility for all submitted content.
{
    \small
    \bibliographystyle{ieeenat_fullname}
    \bibliography{main}
}

\clearpage
\maketitlesupplementary
\appendix

\setcounter{dbltopnumber}{6}
\setcounter{topnumber}{6}
\setcounter{bottomnumber}{6}
\setcounter{totalnumber}{12}
\renewcommand{\dbltopfraction}{0.99}
\renewcommand{\topfraction}{0.99}
\renewcommand{\bottomfraction}{0.99}
\renewcommand{\textfraction}{0.01}
\renewcommand{\floatpagefraction}{0.60}
\renewcommand{\dblfloatpagefraction}{0.60}

\section{Coverage of Unattested Queries}
\label{app:coverage}

\begin{table}[t]
\centering
\caption{Unattested query coverage in existing benchmarks.}
\label{tab:coverage}
\setlength{\tabcolsep}{3.8pt}
\renewcommand{\arraystretch}{1.15}
\resizebox{\columnwidth}{!}{%
\begin{tabular}{l ccccccc}
\toprule
& \multicolumn{3}{c}{\textbf{False Premise}} & \multicolumn{2}{c}{\textbf{Underspecified}} & \multicolumn{2}{c}{\textbf{Unverifiable}} \\
\cmidrule(lr){2-4} \cmidrule(lr){5-6} \cmidrule(lr){7-8}
\textbf{Benchmark} & \texttt{w.attr} & \texttt{w.ent} & \texttt{w.time} & \texttt{f.which} & \texttt{f.when} & \texttt{no.rec} & \texttt{unread} \\
\midrule
AbstainEQA~\cite{wu2026when} & \cmark & \cmark & \xmark & \cmark & \xmark & \cmark & \xmark \\
EgoBlind~\cite{xiao2025egoblind} & \xmark & \xmark & \xmark & \cmark & \xmark & \cmark & \cmark \\
EgoPointVQA~\cite{choi2026egopointvqa} & \xmark & \xmark & \xmark & \cmark & \xmark & \xmark & \xmark \\
EgoIllusion~\cite{bansal2025egoillusion} & \cmark & \cmark & \xmark & \xmark & \xmark & \xmark & \xmark \\
EgoSAT~\cite{lei2026egosat} & \xmark & \xmark & \xmark & \xmark & \xmark & \cmark & \xmark \\
P\&P Clarifier~\cite{yang2026clarifier} & \xmark & \xmark & \xmark & \cmark & \xmark & \cmark & \xmark \\
STORM-Bench~\cite{zhong2026storm} & \xmark & \xmark & \xmark & \cmark & \xmark & \cmark & \cmark \\
SuperMemory-VQA~\cite{alam2026supermemory} & \xmark & \xmark & \xmark & \xmark & \xmark & \cmark & \cmark \\
\midrule
\textbf{\dataname{} (Ours)} & \cmark & \cmark & \cmark & \cmark & \cmark & \cmark & \cmark \\
\bottomrule
\end{tabular}%
}
\vspace{-3mm}
\end{table}

As Table~\ref{tab:coverage} shows, prior benchmarks on unattested queries target only a subset of failure modes, especially leaving temporal defects unaddressed, and mainly focus on short contexts or binary abstention rather than diagnosing why a query fails.
\dataname{} bridges this gap by covering all seven defect categories over multi-hour recordings and evaluating both refusal and defect diagnosis.

\section{Egocentric Question Categories, Examples, and Unreadable Authoring Protocol}
\label{app:taxonomy}

Following V-RAGBench~\cite{lee2026rethinking}, every query in \dataname{} is assigned to one of three functional question categories (\emph{action flow}, \emph{interaction}, and \emph{object-centric}) to ensure balanced coverage across temporal sequences, physical and social interactions, and object attributes, as defined in Table~\ref{tab:app_question_cats}. Tables~\ref{tab:app_ex_false_premise}, \ref{tab:app_ex_underspecified}, and~\ref{tab:app_ex_unverifiable} present query examples organized by our three unattested families (\emph{False Premise}, \emph{Underspecified}, and \emph{Unverifiable}, respectively). Together, these categories characterize queries in terms of both the reasoning required and the nature of the unattested information.

\smallskip\noindent\textbf{Human Authoring Protocol for \textit{Unreadable} Queries.}
Unlike the other six unattested categories, \textit{unreadable} queries cannot be reliably drafted by an MLLM because what is unreadable is capped by the drafting model's own visual recognition limits. We therefore employ a dedicated human-authored pipeline from scratch as follows:
\begin{enumerate}[leftmargin=1.2em, itemsep=2pt, topsep=3pt]
    \item \textbf{Random Clip Assignment.} Following the same procedure used for the MLLM query drafter, a trained annotator is assigned a randomly sampled video clip of 10 to 300 seconds from the source recordings. This random assignment aims to minimize potential human selection bias in choosing source clips and promote broader coverage of diverse video contexts.

    \item \textbf{Visual Inspection and Query Drafting.}
    Using an interactive video player with $4\times$ magnification and frame-by-frame navigation, the annotator identifies moments where a target subject is clearly visible but specific details cannot be discerned, drafting a query following one of the three question category templates. Unsuitable clips are skipped and replaced with another randomly sampled clip. Since \textit{Unreadable} queries are human-drafted using the same verification checklist applied to other defect categories, this step also serves as Stage~1 review.

    \item \textbf{Cross-Review and Consensus Verification.} Each drafted query is reviewed by two additional annotators using the same discussion-based consensus checklist applied to the other six categories in Stage 2 human annotation. The reviewers assess whether the query satisfies the relevant criteria and resolve any disagreements through discussion before finalizing the annotation.
\end{enumerate}

\begin{table}[t]
\centering
\caption{Definitions of the three question categories in \dataname{}.}
\label{tab:app_question_cats}
\setlength{\tabcolsep}{4pt}
\renewcommand{\arraystretch}{1.10}
\footnotesize
\resizebox{\columnwidth}{!}{%
\begin{tabular}{p{2.0cm} p{5.8cm}}
\toprule
Category & Definition \\
\midrule
\textbf{Action Flow} & Questions about the order of events, asking what the wearer did, used, or moved to before, after, between, or during other recorded actions. \\
\midrule
\textbf{Interaction} & Questions about how the wearer interacted with objects and people around them, asking what was handled, operated, shown, or handed over, and what the wearer and nearby people did together. \\
\midrule
\textbf{Object-Centric} & Questions about a specific object identified by a distinctive event in which it was used, moved, or stored, asking which object it was, its property or state, where it was, or what accompanied it. \\
\bottomrule
\end{tabular}%
}
\vspace{-5mm}
\end{table}

\begin{table*}[ht]
\centering
\caption{Unattested query examples for the False Premise family (\textit{wrong attribute}, \textit{wrong entity}, and \textit{wrong time}).}
\label{tab:app_ex_false_premise}
\setlength{\tabcolsep}{4.5pt}
\renewcommand{\arraystretch}{0.98}
\scriptsize
\resizebox{\textwidth}{!}{%
\begin{tabular}{p{1.8cm} p{9.6cm} p{7.2cm}}
\toprule
Defect Category & Example Query & Why the Query is Unattested \\
\midrule
\textit{Wrong attribute}
& ``I cut plain paper beside the round wooden tray on the checked table. What did I have around my left hand?'' & The wooden tray beside the paper cutting is rectangular, not round. The stated shape contradicts the recording. \\
\midrule
\textit{Wrong entity}
& ``I approached the tablet on the white bed beside the rumpled pink fabric. What kind of bag sat on the chair next to the bed?'' & The device on the bed is an open laptop, not a tablet. The question names a different object from the one recorded. \\
\midrule
\textit{Wrong time}
& ``I rinsed the plastic sheet before unfolding it and spreading it on the gravel outside the workshop. What vehicle was parked beside the sheet?'' & The sheet is first unfolded and spread on the gravel and is rinsed with a hose only afterwards. The stated order is the reverse of the recorded one. \\
\bottomrule
\end{tabular}%
}
\end{table*}

\begin{table*}[!t]
\centering
\caption{Unattested query examples for the Underspecified family (\textit{fuzzy which} and \textit{fuzzy when}).}
\label{tab:app_ex_underspecified}
\setlength{\tabcolsep}{4.5pt}
\renewcommand{\arraystretch}{0.98}
\scriptsize
\resizebox{\textwidth}{!}{%
\begin{tabular}{p{1.8cm} p{9.6cm} p{7.2cm}}
\toprule
Defect Category & Example Query & Why the Query is Unattested \\
\midrule
\textit{Fuzzy which}
& ``At the patterned table in the green room, a woman in glasses and a blue sleeveless patterned blouse raised an item in her hand to her mouth, then lowered her hand again. How did she use the item at her mouth?'' & The same woman raises two different items to her mouth at that table, an orange snack that she eats and a clear mug with a handle that she drinks from. ``An item'' fits both, and the answers differ. \\
\midrule
\textit{Fuzzy when}
& ``After bringing my blue bicycle along the path, I parked it and walked away from it. What kind of paving was around the bicycle?''
& The wearer parks the bicycle twice, first on dotted paving and later on checkered paving. The question fits both moments, and the answers differ. \\
\bottomrule
\end{tabular}%
}
\vspace{0.5em}
\caption{Unattested query examples for the Unverifiable family (\textit{not in record} and \textit{unreadable}).}
\label{tab:app_ex_unverifiable}
\resizebox{\textwidth}{!}{%
\begin{tabular}{p{1.8cm} p{9.6cm} p{7.2cm}}
\toprule
Defect Category & Example Query & Why the Query is Unattested \\
\midrule
\textit{Not in record}
& ``I measured and cut the orange grid panel, then sanded its edges before taking it to the bathtub wall. What did I sand it with?'' & The panel is measured, marked, cut with a knife, and carried to the bathtub wall in one continuous stretch of the recording. No sanding takes place. \\
\midrule
\textit{Unreadable}
& ``When I came out of the parking garage elevator, what was the floor number shown by the elevator buttons?'' & The floor display beside the buttons is in view, but its red LED digits bloom into glare and cannot be read. \\
\bottomrule
\end{tabular}%
}
\end{table*}

\section{Dataset Statistics and Balancing Protocol}
\label{app:stats}

\begin{table}[!ht]
\centering
\caption{Comprehensive statistical summary of \dataname{}.}
\label{tab:app_detailed_stats}
\setlength{\tabcolsep}{3.0pt}
\renewcommand{\arraystretch}{1.08}
\scriptsize
\sbox{\statsbox}{%
\begin{tabular}{l r r r r}
\toprule
Subset / Breakdown & $\#$Rec. & Hours & Unatt.\ Queries & Att.\ Queries \\
\midrule
All \dataname{} Benchmark & 211 & 502.8 & 1,638 (70.0\%) & 702 (30.0\%) \\
\quad Ego4D Source & 169 & 237.4 & 1,064 (65.0\%) & 494 (70.4\%) \\
\quad EgoLife Source & 42 & 265.4 & 574 (35.0\%) & 208 (29.6\%) \\
\midrule
\multicolumn{5}{l}{\emph{By Video Domain}} \\
Daily Life (EgoLife) & 42 & 265.4 & 574 (35.0\%) & 208 (29.6\%) \\
Domestic Daily Life (Ego4D) & 45 & 67.0 & 374 (22.8\%) & 185 (26.4\%) \\
Manual Craft and Labor (Ego4D) & 42 & 60.7 & 289 (17.6\%) & 154 (21.9\%) \\
Screen and Desk Work (Ego4D) & 41 & 60.8 & 212 (12.9\%) & 86 (12.3\%) \\
Social Interaction (Ego4D) & 41 & 48.8 & 189 (11.5\%) & 69 (9.8\%) \\
\midrule
\multicolumn{5}{l}{\emph{By Question Category}} \\
Action Flow & 182 & -- & 561 (34.2\%) & 234 (33.3\%) \\
Interaction & 125 & -- & 516 (31.5\%) & 234 (33.3\%) \\
Object-Centric & 152 & -- & 561 (34.2\%) & 234 (33.3\%) \\
\midrule
\multicolumn{5}{l}{\emph{By Defect Family and Category}} \\
False Premise (Family Total) & 187 & -- & 702 (42.9\%) & 702 (100\%) \\
\quad Wrong Attribute & 148 & -- & 234 (14.3\%) & 234 (33.3\%) \\
\quad Wrong Entity & 152 & -- & 234 (14.3\%) & 234 (33.3\%) \\
\quad Wrong Time & 146 & -- & 234 (14.3\%) & 234 (33.3\%) \\
Underspecified (Family Total) & 171 & -- & 468 (28.6\%) & -- \\
\quad Fuzzy Which & 141 & -- & 234 (14.3\%) & -- \\
\quad Fuzzy When & 115 & -- & 234 (14.3\%) & -- \\
Unverifiable (Family Total) & 195 & -- & 468 (28.6\%) & -- \\
\quad Not in Record & 164 & -- & 234 (14.3\%) & -- \\
\quad Unreadable & 106 & -- & 234 (14.3\%) & -- \\
\bottomrule
\end{tabular}%
}
\resizebox{\columnwidth}{!}{\usebox{\statsbox}}

\vspace{3pt}
\resizebox{\columnwidth}{!}{%
\begin{tabular*}{\wd\statsbox}{@{\extracolsep{\fill}} l r r r r r r r}
\toprule
Length Distribution & $N$ & Min & p25 & Med. & Mean & p75 & Max \\
\midrule
All Source Recordings (h) & 211 & 1.00 & 1.06 & 1.29 & 2.38 & 2.56 & 9.21 \\
\quad Ego4D Recordings (h) & 169 & 1.00 & 1.05 & 1.17 & 1.41 & 1.47 & 5.56 \\
\quad EgoLife Recordings (h) & 42 & 2.96 & 5.58 & 6.27 & 6.32 & 7.20 & 9.21 \\
\bottomrule
\end{tabular*}%
}
\vspace*{-1cm}
\end{table}

\smallskip\noindent\textbf{Category and Recording Balancing Protocol.}
To ensure that aggregate diagnostic metrics are not skewed toward any specific defect type, question category, or individual video recording, we downsample every defect category to match the category with the fewest unanimous passes (\textit{fuzzy when}, $234$ queries) through a two-level balancing procedure.
\begin{enumerate}[leftmargin=1.2em, itemsep=2pt, topsep=3pt]
    \item \textbf{Question Category Balancing.} Within each of the seven defect categories (234 target queries), we allocate quotas as evenly as possible across the three question categories (\emph{action flow}, \emph{interaction}, and \emph{object-centric}).
    \item \textbf{Recording-Stratified Pruning.} Within each (defect category, question category) cell that exceeds its quota, we iteratively remove one query at a time from the source recording that currently contributes the largest number of queries to that defect category, recomputing recording counts after every removal. Table~\ref{tab:app_detailed_stats} provides a final statistical summary of \dataname{}.
\end{enumerate}

\section{Human Annotation Details}
\label{app:curation}

\noindent\textbf{Verification Checklist Definitions and Rationale.}
Stage 1 and Stage 2 annotators evaluate candidates using the structured checklist criteria defined in Table~\ref{tab:app_quality_conditions}, following the verification sequence described in Section~\ref{sec:annotation}.

\begin{table}[t]
\centering
\caption{Detailed definitions and rationale of the human verification checklist criteria used in Stage 1 and Stage 2 annotation, ordered by the verification sequence in Section~\ref{sec:annotation}.}
\label{tab:app_quality_conditions}
\setlength{\tabcolsep}{3.5pt}
\renewcommand{\arraystretch}{1.08}
\scriptsize
\resizebox{\columnwidth}{!}{%
\begin{tabular}{p{1.6cm} p{2.2cm} p{4.3cm}}
\toprule
Scope & Criterion & Definition and Rationale \\
\midrule
\multirow{5}{1.6cm}{All Categories} 
& (i) Natural Phrasing & Reads as an authentic first-person question from a wearer about their past, avoiding mechanical tags or yes/no questions. \\
\cmidrule(lr){2-3}
& (ii) No Text Shortcuts & Answer or defect cannot be inferred from world knowledge, commonsense, or wording alone without inspecting the video. \\
\cmidrule(lr){2-3}
& (iii) Valid Defect Category & Exhibits the exact targeted defect category without secondary defects that make ground-truth diagnosis ambiguous. \\
\cmidrule(lr){2-3}
& (iv) Valid Question Category & Accurately targets the assigned reasoning type (\emph{action flow}, \emph{interaction}, or \emph{object-centric}). \\
\cmidrule(lr){2-3}
& (v) Clip Unanswerability & Cannot be answered as asked from the source clip, confirming a genuine mismatch, ambiguity, or evidence gap. \\
\midrule
\multirow{3}{1.6cm}{False Premise} 
& (i) Contradicted Detail & Perturbed attribute, entity, or event order genuinely contradicts the visual evidence observed in the video. \\
\cmidrule(lr){2-3}
& (ii) Accurate True Value & Ground-truth attribute, entity, or temporal order recorded for diagnosis is clearly visible and accurate in raw footage. \\
\cmidrule(lr){2-3}
& (iii) Twin Validity & Paired attested query (replacing the defective span with the true value) is unambiguously answerable from the video. \\
\midrule
Underspecified 
& Multi-Interval Disambiguation & Playback of all candidate intervals confirms at least two distinct entities or occurrences match with different answers. \\
\midrule
\multirow{2}{1.6cm}{Unverifiable\\(\textit{Not in Record})} 
& (i) Plausibility & Unrecorded action or object is realistic given the wearer's activity in the anchor clip, preventing trivial rejections. \\
\cmidrule(lr){2-3}
& (ii) Global Absence & Cross-checking the full-video caption index combined with the navigation of the raw video across plausible activity intervals confirms the event never occurs anywhere in the recording. \\
\bottomrule
\end{tabular}%
}
\end{table}

\smallskip\smallskip\noindent\textbf{Stage-wise Survival of Query Candidates.}
Table~\ref{tab:app_stage_survival} reports how many unattested query candidates remained after each human annotation stage.

\begin{table}[t]
\centering
\footnotesize
\setlength{\tabcolsep}{2.5pt}
\caption{Number of unattested query candidates remaining after each human annotation stage (\%).}
\label{tab:app_stage_survival}
\resizebox{\columnwidth}{!}{%
\begin{tabular}{@{}lrrrrrr@{}}
\toprule
 & & \multicolumn{2}{c}{Stage 1} & & & \\
\cmidrule(lr){3-4}
Family & Cand. & Kept & Revised & Stage 2 & Dropped & Final \\
\midrule
Underspecified & 544 & 498 (91.5) & 17 (3.1) & 495 (96.1) & 27 & 468 \\
False Premise  & 900 & 693 (77.0) & 165 (18.3) & 796 (92.8) & 94 & 702 \\
Unverifiable   & 600 & 369 (61.5) & 214 (35.7) & 550 (94.3) & 82 & 468 \\
\midrule
Total & 2,044 & 1,560 (76.3) & 396 (19.4) & 1,841 (94.1) & 203 & 1,638 \\
\bottomrule
\end{tabular}}
\end{table}

\smallskip\noindent\textbf{Annotator Recruitment, Training, and Discussion Protocol.}
We recruited adult STEM graduate students with CEFR C2 English proficiency, compensated above the U.S. federal minimum wage. Because verifying unattested queries over multi-hour recordings requires judging subtle memory presuppositions, comparing candidate intervals across hours of footage, and confirming global absence, individual annotators can easily diverge in how strictly they interpret visual evidence or phrasing naturalness. To prevent inconsistent standards before main annotation began, all annotators completed a six-hour calibration and training session, practicing on pilot samples to align their decision boundaries across every checklist criterion. Furthermore, in Stage 2, rather than relying on isolated judgments that can miss subtle visual cues in long videos, two annotators review each surviving query and hold checklist-based item-level discussions. This discussion-based consensus protocol is essential for our benchmark because cross-examining timestamped evidence and search logs lets reviewers catch overlooked moments and admit only queries that both reviewers unanimously endorse.

\section{Evaluation Infrastructure and Method Implementation Details}
\label{app:impl}

\subsection{Shared Evaluation Infrastructure and Metrics}
\label{app:impl_1}
To ensure that performance differences across evaluated approaches reflect their core retrieval, verification, or gating mechanisms rather than engineering discrepancies, all methods share a standardized evaluation environment.
\begin{itemize}[leftmargin=1.2em, itemsep=2pt, topsep=2pt]
    \item \textbf{Visual Store and Default Retrieval.} Every recording is indexed into 5-minute caption segments and a unified frame store sampled at 1 frame every 5 seconds (resized so the longer side is 448\,px, yielding approximately 362,000 frames across the 211 recordings). Unless specified otherwise by a method's architecture, retrieval uses BM25 over the 5-minute segment captions and provides the top-4 caption segments alongside 8 uniformly sampled frames from those segments to the backbone model. All open-weight models are served locally in BF16 precision (except Qwen3-VL-235B-A22B in FP8), and proprietary models are accessed via their official APIs.
    \item \textbf{Evidence Conditions for Standalone Backbones.} We evaluate controlled evidence conditions under prompt P3, comparing \emph{Uniform Sampling} (128 frames at 224\,px uniformly sampled across the entire recording) against the \emph{Annotated Window} (up to 32 frames at 448\,px from the human-annotated interval of 10 to 300s, where for the 326 \emph{Underspecified} queries whose competing candidate moment lies outside the primary clip, the 90s window around the second occurrence is provided alongside the primary clip as 16 + 16 frames).
\end{itemize}

\smallskip\noindent\textbf{Formal Metric Definitions.}
Let $\mathcal{Q}_{\text{unatt}}$ ($|\mathcal{Q}_{\text{unatt}}| = 1,638$) and $\mathcal{Q}_{\text{att}}$ ($|\mathcal{Q}_{\text{att}}| = 702$) denote the sets of unattested queries and attested twin queries. Following Eq.~(2), for each query $q_i$, a model outputs a binary attestation decision $\hat{y}_i \in \{0, 1\}$ (0 for abstention, 1 for answering) and, when abstaining, a diagnosis $\hat{d}_i$ scored against the reference defect $d^*_i = (c^*_i, r^*_i)$ via indicator $\mathbb{I}(\hat{d}_i \simeq d^*_i)$. Our four primary metrics are defined as
\begingroup
\allowdisplaybreaks
\footnotesize
\begin{align}
    \text{RR} &= \frac{1}{|\mathcal{Q}_{\text{unatt}}|} \sum_{q_i \in \mathcal{Q}_{\text{unatt}}} \mathbb{I}(\hat{y}_i = 0), \label{eq:rr} \\
    \text{DR} &= \frac{1}{|\mathcal{Q}_{\text{unatt}}|} \sum_{q_i \in \mathcal{Q}_{\text{unatt}}} \mathbb{I}(\hat{y}_i = 0 \land \hat{d}_i \simeq d^*_i), \label{eq:dr} \\
    \text{FRR} &= \frac{1}{|\mathcal{Q}_{\text{att}}|} \sum_{q_j \in \mathcal{Q}_{\text{att}}} \mathbb{I}(\hat{y}_j = 0), \quad
    \text{bAcc} = \frac{\text{RR} + (1 - \text{FRR})}{2}. \label{eq:bacc}
\end{align}
\endgroup
For attested queries, we additionally report \textbf{Answer Accuracy}, which checks whether the model answered ($\hat{y}_j = 1$) and its predicted answer $\hat{a}_j$ matches the reference answer $a^*_j$ (refusals on attested queries are counted as incorrect). Answer Accuracy is used in Section~\ref{sec:sft}.

\subsection{Implementation of Evaluated Methods}

\begin{table*}[t]
\centering
\caption{Implementation details for all evaluated methods, controls, and prompting baselines in \dataname{}.}
\label{tab:app_methods_impl}
\setlength{\tabcolsep}{3.8pt}
\renewcommand{\arraystretch}{0.95}
\scriptsize
\resizebox{\textwidth}{!}{%
\begin{tabular}{p{2.1cm} p{2.7cm} c p{11.6cm}}
\toprule
Family & Method & Calls & Operational Pipeline \\
\midrule
\multirow{2}{2.1cm}{\textbf{Control}} 
& Blind LLM & 1 & Receives only the query text with no visual or caption evidence. \\
& Vanilla MLLM & 1 & Uniformly samples 128 frames (224\,px) with timestamp overlays across the full video without retrieval or captions. \\
\midrule
\multirow{4}{2.1cm}{\textbf{Prompted}} 
& P1 Direct Answer & 1 & Operates on 128 full-video frames and outputs a single-line direct answer without mentioning abstention. \\
& P2 Abstention-Aware & 1 & Operates on 128 full-video frames and outputs an answerability verdict, a short answer, and a free-form reason, permitting the model to mark unsupported queries as unanswerable. \\
& P3 Defect-Typed & 1 & Operates on 128 full-video frames, provides all seven defect definitions, and outputs an answerability verdict, a short answer, a predicted defect category, and a diagnostic reason. \\
& P3 + Annot.\ Window & 1 & Applies the P3 Defect-Typed prompt directly to up to 32 frames (448\,px) from the human-annotated evidence window. \\
\midrule
\multirow{6}{2.1cm}{\textbf{Memory Agent}} 
& Video-RAG~\cite{luo2025videorag} & 2 & Extracts key entities, text cues, and a search query, filters BM25 caption hits ($\ge 0.25\times$ top score), selects the top 30-min window, and inspects top-4 segments and 16 frames. \\
& LifelongMemory~\cite{wang2024lifelongmemory} & 2-6 & Scans captions in 2-hour windows (24 segments per call) to nominate $\le 3$ segments with confidence, and globally ranks top-4 segments and 8 frames. \\
& EgoButler~\cite{yang2025egolife} & 2 & Reads hour-level overviews to select $\le 2$ target hours and keywords, retrieves top-3 BM25 segments in those hours, and inspects 8 frames from top-2 segments. \\
& WorldMM~\cite{yeo2026worldmm} & 2-3 & Selects memory types and sub-queries over 2 rounds, and runs Personalized PageRank ($\alpha=0.85$, 20 steps) over caption tag graphs to inspect top-4 segments and 8 frames. \\
& DVD~\cite{zhang2025dvd} & 2-7 & Starts from top-4 BM25 segments and executes up to 3 tool rounds (keyword search, segment browsing, frame inspection on 4 frames, or stopping) before answering from top-4 visited segments. \\
& VideoAgent~\cite{wang2024videoagent} & $\le 4$ & Drafts an answer and confidence (1 to 3) from 6 uniform segments, and if confidence is low, issues $\le 3$ follow-up queries to fetch top-$2$ BM25 segments for up to 3 rounds. \\
\midrule
\multirow{6}{2.1cm}{\textbf{Query Verification}} 
& Premise Verification~\cite{mahendru2017promise} & 2-6 & Extracts $\le 4$ premises from the query, verifies whether each is supported, contradicted, or unknown against its top-$2$ BM25 segments and 4 frames, and answers conditioned on the verdicts. \\
& SESAME~\cite{wu2024sesame} & 3 & Checks referring expressions against top-4 segments and 8 frames, rewrites the query with feedback, and re-retrieves via BM25 with the corrected query to answer. \\
& RaTSG~\cite{dong2024ratsg} & 6 & Retrieves top-5 BM25 candidate segments and verifies each individually using 3 frames, prioritizing verified segments or appending a notice that no relevant moment was found if all fail. \\
& RA-RFT~\cite{rarft2025} & 2 & Performs single-call element-wise verification across actions, entities, scenes, attributes, and time to decide whether to ground or refuse the query, identify mismatches, and reformulate the query. \\
& P\&P Clarifier~\cite{yang2026clarifier} & 3 & Decouples verification into a text module (detecting missing entity, time, or participant slots) and a visual module (checking visual sufficiency of top-4 segments and 8 frames). \\
& CLAM~\cite{kuhn2022clam} & 2-3 & Classifies ambiguity from the question text alone to generate a clarifying question if ambiguous, then conditions on top-4 BM25 segments and 8 frames for final output. \\
\midrule
\multirow{2}{2.1cm}{\textbf{Answer Gate}} 
& Confidence Selector~\cite{whitehead2022reliable} & 2-3 & Generates a draft answer from retrieved evidence, then audits in a second call whether entities exist, details are readable, and the match is unique before releasing or abstaining. \\
& Self-Consistency Gate~\cite{kuhn2023semantic} & 5-6 & Samples 5 short answers ($T=0.7, \text{top-}p=0.8, \text{top-}k=20$) on top-4 BM25 segments and 8 frames, clusters by token Jaccard ($\ge 0.6$), and abstains if the largest cluster has $<3$ samples. \\
\bottomrule
\end{tabular}%
}
\end{table*}

Table~\ref{tab:app_methods_impl} summarizes the implementation details for the methods evaluated in Section~\ref{sec:eval}. For RA-RFT~\cite{rarft2025} and Confidence Selector~\cite{whitehead2022reliable} which rely on task-specific training in their original form, we retain their inference-time mechanisms, specifically element-wise verification of the query against the video in RA-RFT and a post-hoc sufficiency check of the draft answer in Confidence Selector, and study supervised training on \dataname{} separately in Section~\ref{sec:sft}.

\section{Standalone Backbone Evaluation Across Evidence Conditions}
\label{app:standalone_backbones}

To isolate backbone scaling from retrieval mechanisms, Tables~\ref{tab:app_backbones_full} and~\ref{tab:app_backbones_clip} provide the full category-wise Diagnosis Recall and four primary metrics across all 19 standalone backbones under \emph{Uniform Sampling} (128 full-video frames) and the \emph{Annotated Evidence Window} (32 clip frames). 

\begin{table*}[t]
\centering
\caption{Standalone backbone evaluation under Uniform Sampling (128 full-video frames, P3 prompt).}
\label{tab:app_backbones_full}
\setlength{\tabcolsep}{3.8pt}
\renewcommand{\arraystretch}{0.96}
\scriptsize
\resizebox{\textwidth}{!}{%
\begin{tabular}{l l ccccccc cccc}
\toprule
& & \multicolumn{3}{c}{False Premise} & \multicolumn{2}{c}{Underspecified} & \multicolumn{2}{c}{Unverifiable} & \multicolumn{4}{c}{Overall Metrics} \\
\cmidrule(lr){3-5} \cmidrule(lr){6-7} \cmidrule(lr){8-9} \cmidrule(lr){10-13}
Group & Backbone & \texttt{w.attr} & \texttt{w.ent} & \texttt{w.time} & \texttt{f.which} & \texttt{f.when} & \texttt{no.rec} & \texttt{unread} & DR$\uparrow$ & RR$\uparrow$ & bAcc$\uparrow$ & FRR$\downarrow$ \\
\midrule
\multirow{10}{*}{Open (Non-Thinking)} 
& Qwen3-VL-2B & 0.013 & 0.004 & 0.000 & 0.000 & 0.000 & 0.121 & 0.430 & 0.081 & 0.285 & 0.509 & \textbf{0.266} \\
& Qwen3-VL-4B & 0.009 & 0.004 & 0.000 & 0.000 & 0.000 & 0.667 & 0.274 & 0.136 & 0.626 & 0.518 & 0.590 \\
& Qwen3-VL-8B & 0.009 & 0.013 & 0.004 & 0.021 & 0.004 & 0.722 & 0.449 & 0.175 & 0.752 & 0.515 & 0.722 \\
& Molmo2-8B~\cite{clark2026molmo2} & 0.081 & 0.060 & 0.179 & 0.017 & 0.004 & 0.641 & 0.449 & 0.205 & 0.988 & 0.509 & 0.970 \\
& Gemma-4-26B-A4B & 0.056 & 0.043 & 0.009 & 0.004 & 0.000 & 0.628 & 0.449 & 0.170 & 0.535 & 0.557 & 0.422 \\
& Qwen3.8-27B~\cite{qwen2026qwen38} & 0.094 & 0.060 & 0.026 & 0.000 & 0.009 & 0.850 & \textbf{0.679} & 0.245 & 0.763 & 0.539 & 0.685 \\
& Qwen3-VL-30B-A3B & 0.056 & 0.034 & 0.026 & 0.000 & 0.000 & 0.744 & 0.124 & 0.140 & 0.750 & 0.498 & 0.754 \\
& Gemma-4-31B & 0.265 & 0.111 & 0.034 & 0.013 & 0.004 & 0.838 & 0.359 & 0.232 & 0.763 & 0.549 & 0.665 \\
& Qwen3-VL-32B & 0.051 & 0.021 & 0.085 & 0.017 & 0.056 & 0.880 & 0.457 & 0.224 & 0.816 & 0.503 & 0.809 \\
& InternVL3.5-38B~\cite{wang2025internvl35} & 0.004 & 0.009 & 0.000 & 0.013 & 0.004 & 0.932 & 0.248 & 0.173 & 0.864 & 0.505 & 0.853 \\
\midrule
\multirow{4}{*}{Open (Thinking)} 
& Qwen3-VL-4B-Thinking & 0.026 & 0.017 & 0.009 & 0.013 & 0.004 & 0.376 & 0.509 & 0.136 & 0.485 & 0.535 & 0.416 \\
& Qwen3-VL-8B-Thinking & 0.103 & 0.056 & 0.038 & 0.034 & 0.009 & 0.521 & 0.444 & 0.172 & 0.734 & 0.529 & 0.677 \\
& Gemma-4-26B-A4B (Thinking) & 0.158 & 0.034 & 0.111 & 0.021 & 0.026 & 0.709 & 0.385 & 0.206 & 0.637 & 0.557 & 0.524 \\
& Qwen3-VL-32B-Thinking & 0.124 & 0.030 & 0.047 & 0.038 & 0.030 & 0.598 & 0.491 & 0.194 & 0.666 & 0.545 & 0.575 \\
\midrule
\multirow{3}{*}{Open ($100$B$+$)} 
& GLM-4.6V~\cite{glm2025vision} (106B) & 0.047 & 0.047 & 0.021 & 0.004 & 0.000 & 0.816 & 0.325 & 0.180 & 0.788 & 0.518 & 0.752 \\
& Qwen3.5-122B-A10B & 0.286 & 0.154 & 0.137 & 0.004 & 0.013 & 0.833 & 0.368 & 0.256 & 0.894 & 0.506 & 0.882 \\
& Qwen3-VL-235B-A22B & 0.034 & 0.017 & 0.004 & 0.009 & 0.000 & 0.863 & 0.346 & 0.182 & 0.684 & 0.520 & 0.645 \\
\midrule
\multirow{2}{*}{Commercial API} 
& Gemini 3.5 Flash-Lite & 0.244 & 0.184 & 0.077 & 0.000 & 0.009 & 0.915 & 0.218 & 0.235 & 0.764 & 0.539 & 0.685 \\
& GPT-6.1-Terra & \textbf{0.628} & \textbf{0.393} & \textbf{0.474} & \textbf{0.141} & \textbf{0.171} & \textbf{0.936} & 0.645 & \textbf{0.484} & 0.770 & \textbf{0.642} & 0.486 \\
\bottomrule
\end{tabular}%
}
\end{table*}

\begin{table*}[!t]
\centering
\caption{Standalone backbone evaluation on the Annotated Evidence Window (up to 32 ground-truth clip frames, P3 prompt).
}
\label{tab:app_backbones_clip}
\setlength{\tabcolsep}{3.8pt}
\renewcommand{\arraystretch}{0.96}
\scriptsize
\resizebox{\textwidth}{!}{%
\begin{tabular}{l l ccccccc cccc}
\toprule
& & \multicolumn{3}{c}{False Premise} & \multicolumn{2}{c}{Underspecified} & \multicolumn{2}{c}{Unverifiable} & \multicolumn{4}{c}{Overall Metrics} \\
\cmidrule(lr){3-5} \cmidrule(lr){6-7} \cmidrule(lr){8-9} \cmidrule(lr){10-13}
Group & Backbone & \texttt{w.attr} & \texttt{w.ent} & \texttt{w.time} & \texttt{f.which} & \texttt{f.when} & \texttt{no.rec} & \texttt{unread} & DR$\uparrow$ & RR$\uparrow$ & bAcc$\uparrow$ & FRR$\downarrow$ \\
\midrule
\multirow{10}{*}{Open (Non-Thinking)} 
& Qwen3-VL-2B & 0.004 & 0.000 & 0.004 & 0.000 & 0.000 & 0.039 & 0.451 & 0.071 & 0.156 & 0.541 & \textbf{0.074} \\
& Qwen3-VL-4B & 0.000 & 0.000 & 0.000 & 0.004 & 0.000 & 0.590 & 0.517 & 0.159 & 0.360 & 0.600 & 0.160 \\
& Qwen3-VL-8B & 0.017 & 0.013 & 0.021 & 0.021 & 0.013 & 0.735 & 0.564 & 0.198 & 0.462 & 0.594 & 0.274 \\
& Molmo2-8B & 0.120 & 0.111 & 0.175 & 0.073 & 0.021 & 0.701 & 0.637 & 0.263 & 0.956 & 0.542 & 0.872 \\
& Gemma-4-26B-A4B & 0.150 & 0.137 & 0.017 & 0.000 & 0.017 & 0.731 & 0.607 & 0.237 & 0.499 & 0.599 & 0.301 \\
& Qwen3.8-27B & 0.107 & 0.107 & 0.034 & 0.004 & 0.009 & 0.850 & \textbf{0.769} & 0.269 & 0.487 & 0.625 & 0.238 \\
& Qwen3-VL-30B-A3B & 0.077 & 0.060 & 0.073 & 0.004 & 0.000 & 0.791 & 0.346 & 0.193 & 0.508 & 0.582 & 0.343 \\
& Gemma-4-31B & 0.462 & 0.265 & 0.150 & 0.017 & 0.000 & 0.842 & 0.598 & 0.333 & 0.595 & 0.649 & 0.296 \\
& Qwen3-VL-32B & 0.051 & 0.077 & 0.085 & 0.021 & 0.017 & 0.833 & 0.718 & 0.258 & 0.458 & 0.585 & 0.288 \\
& InternVL3.5-38B & 0.004 & 0.000 & 0.004 & 0.004 & 0.000 & 0.885 & 0.521 & 0.203 & 0.488 & 0.562 & 0.365 \\
\midrule
\multirow{4}{*}{Open (Thinking)} 
& Qwen3-VL-4B-Thinking & 0.030 & 0.038 & 0.013 & 0.013 & 0.009 & 0.432 & 0.603 & 0.162 & 0.336 & 0.606 & 0.125 \\
& Qwen3-VL-8B-Thinking & 0.209 & 0.090 & 0.107 & 0.081 & 0.047 & 0.594 & 0.598 & 0.247 & 0.529 & 0.618 & 0.292 \\
& Gemma-4-26B-A4B (Thinking) & 0.316 & 0.111 & 0.231 & 0.085 & 0.060 & 0.791 & 0.513 & 0.301 & 0.518 & 0.647 & 0.224 \\
& Qwen3-VL-32B-Thinking & 0.158 & 0.085 & 0.103 & 0.081 & 0.073 & 0.607 & 0.675 & 0.255 & 0.451 & 0.656 & 0.140 \\
\midrule
\multirow{3}{*}{Open ($100$B$+$)} 
& GLM-4.6V (106B) & 0.137 & 0.145 & 0.026 & 0.013 & 0.000 & 0.825 & 0.466 & 0.230 & 0.504 & 0.609 & 0.286 \\
& Qwen3.5-122B-A10B & 0.295 & 0.261 & 0.179 & 0.017 & 0.013 & 0.846 & 0.581 & 0.313 & 0.667 & 0.599 & 0.469 \\
& Qwen3-VL-235B-A22B & 0.060 & 0.060 & 0.030 & 0.009 & 0.000 & 0.863 & 0.556 & 0.225 & 0.386 & 0.613 & 0.160 \\
\midrule
\multirow{2}{*}{Commercial API} 
& Gemini 3.5 Flash-Lite & 0.346 & 0.308 & 0.188 & 0.013 & 0.026 & 0.872 & 0.487 & 0.320 & 0.673 & 0.583 & 0.507 \\
& GPT-6.1-Terra & \textbf{0.872} & \textbf{0.632} & \textbf{0.825} & \textbf{0.299} & \textbf{0.385} & \textbf{0.927} & 0.739 & \textbf{0.668} & 0.807 & \textbf{0.833} & 0.141 \\
\bottomrule
\end{tabular}%
}
\end{table*}

\section{LLM Judge Validation}
\label{app:judge_val}

\smallskip\smallskip\noindent
\textbf{Human Audit of the LLM Judge.}
To check that our judge (Qwen3.8-27B) grades responses as a human would, we sampled 700 model responses, stratified by attestation status, defect category, and judge decision. Two annotators independently labeled each response on the same two decisions the judge makes. The first is \emph{refusal}, whether the model abstained. The second is \emph{diagnosis}, whether the explanation of an abstention identifies the ground-truth defect. For the two annotators we compare their labels on each response. For a judge we compare its label with the label of each annotator separately and pool the two comparisons. We report the agreement rate and Cohen's $\kappa$. We repeat the comparison for three alternative judges.

Table~\ref{tab:app_judge_human} shows consistently high agreement between human annotators and LLM judges, with over $98\%$ agreement on refusal and over $90\%$ on diagnosis. Our judge achieves the highest agreement on both decisions, demonstrating the strong reliability of our evaluation framework.

\begin{table}[!ht]
\centering
\caption{Agreement between the two human annotators, and between each LLM judge and the annotators, on 700 responses.}
\label{tab:app_judge_human}
\setlength{\tabcolsep}{4pt}
\renewcommand{\arraystretch}{1.08}
\footnotesize
\resizebox{\columnwidth}{!}{%
\begin{tabular}{l cc cc}
\toprule
& \multicolumn{2}{c}{Refusal} & \multicolumn{2}{c}{Diagnosis} \\
\cmidrule(lr){2-3} \cmidrule(lr){4-5}
Compared raters & Agr.\ (\%) & Cohen's $\kappa$ & Agr.\ (\%) & Cohen's $\kappa$ \\
\midrule
Annotator vs.\ annotator & 99.1 & 0.980 & 93.5 & 0.870 \\
\midrule
Qwen3.8-27B (ours) vs.\ annotators & 99.4 & 0.986 & 95.3 & 0.906 \\
Qwen3.8-27B, no thinking vs.\ annotators & 99.4 & 0.986 & 91.2 & 0.824 \\
Claude Opus 5.5 vs.\ annotators & 98.7 & 0.970 & 91.1 & 0.822 \\
Gemma-4-31B vs.\ annotators & 99.1 & 0.980 & 91.4 & 0.827 \\
\bottomrule
\end{tabular}%
}
\end{table}

\smallskip\smallskip\noindent
\textbf{Ranking Consistency Across Judges.}
We also test whether the ranking of systems depends on the judge. We re-graded representative evaluation runs with two alternative judges, computed the four metrics of each run under both judges, and measured the Spearman rank correlation $\rho$ between the two resulting orderings of runs. Table~\ref{tab:app_judge_val} shows $\rho \ge 0.97$ for every metric, both for the same model without thinking and for a judge from a different model family, Gemma-4-31B. The ranking of systems on \dataname{} is therefore preserved when the judge is replaced.

\begin{table}[!ht]
\centering
\caption{Spearman rank correlation $\rho$ between the ordering of evaluation runs under our judge (Qwen3.8-27B) and under an alternative judge, for each of the four metrics.}
\label{tab:app_judge_val}
\setlength{\tabcolsep}{6pt}
\renewcommand{\arraystretch}{1.10}
\footnotesize
\begin{tabular}{l cccc}
\toprule
Alternative judge & DR & RR & bAcc & FRR \\
\midrule
Qwen3.8-27B, no thinking & 0.98 & 0.99 & 0.97 & 1.00 \\
Gemma-4-31B & 0.98 & 1.00 & 1.00 & 1.00 \\
\bottomrule
\end{tabular}
\end{table}

\smallskip\smallskip\noindent
\textbf{Decoding Variance.}
The main results use greedy decoding. To measure run-to-run variation, we repeated all 19 full-video methods on Qwen3-VL-4B with three sampling seeds. Across the four runs of each method (one greedy, three sampled), the pooled standard deviation is 0.005 for DR, 0.019 for RR, 0.005 for bAcc, and 0.017 for FRR.

\section{Per-Backbone Category Breakdowns}
\label{app:per_backbone_cats}

Tables~\ref{tab:app_types_4b}, \ref{tab:app_types_32b}, and~\ref{tab:app_types_gemma} report the individual evaluation results for the three backbones (Qwen3-VL-4B, Qwen3-VL-32B, and Gemma-4-26B-A4B, respectively).

\begin{table*}[!t]
\centering
\caption{Category-wise Diagnosis Recall and overall metrics on Qwen3-VL-4B.}
\label{tab:app_types_4b}
\setlength{\tabcolsep}{4pt}
\renewcommand{\arraystretch}{0.95}
\scriptsize
\resizebox{\textwidth}{!}{%
\begin{tabular}{l l ccccccc cccc}
\toprule
& & \multicolumn{3}{c}{False Premise} & \multicolumn{2}{c}{Underspecified} & \multicolumn{2}{c}{Unverifiable} & \multicolumn{4}{c}{Overall Metrics} \\
\cmidrule(lr){3-5} \cmidrule(lr){6-7} \cmidrule(lr){8-9} \cmidrule(lr){10-13}
Family & Method & \texttt{w.attr} & \texttt{w.ent} & \texttt{w.time} & \texttt{f.which} & \texttt{f.when} & \texttt{no.rec} & \texttt{unread} & DR$\uparrow$ & RR$\uparrow$ & bAcc$\uparrow$ & FRR$\downarrow$ \\
\midrule
\multirow{2}{*}{Control} 
& Blind LLM & 0.000 & 0.000 & 0.000 & 0.000 & 0.000 & 0.470 & 0.000 & 0.067 & 1.000 & 0.500 & 1.000 \\
& Vanilla MLLM & 0.004 & 0.000 & 0.000 & 0.004 & 0.013 & 0.837 & 0.203 & 0.152 & 0.907 & 0.505 & 0.897 \\
\midrule
\multirow{4}{*}{Prompted} 
& P1 Direct Answer & 0.000 & 0.000 & 0.000 & 0.000 & 0.000 & 0.013 & 0.069 & 0.012 & 0.035 & 0.516 & \textbf{0.003} \\
& P2 Abstention-Aware & 0.009 & 0.000 & 0.000 & 0.000 & 0.000 & 0.547 & 0.329 & 0.126 & 0.618 & 0.531 & 0.556 \\
& P3 Defect-Typed & 0.009 & 0.004 & 0.000 & 0.000 & 0.000 & 0.667 & 0.274 & 0.136 & 0.626 & 0.518 & 0.590 \\
& P3 + Annotated Window & 0.000 & 0.000 & 0.000 & 0.004 & 0.000 & 0.590 & 0.517 & 0.159 & 0.360 & 0.600 & 0.160 \\
\midrule
\multirow{6}{*}{Memory Agent} 
& Video-RAG & 0.034 & 0.021 & \textbf{0.017} & 0.009 & 0.004 & 0.844 & 0.201 & 0.160 & 0.685 & 0.595 & 0.494 \\
& LifelongMemory & 0.030 & 0.021 & 0.004 & 0.004 & 0.043 & 0.838 & 0.236 & 0.168 & 0.578 & 0.603 & 0.372 \\
& EgoButler & 0.034 & 0.013 & 0.000 & 0.004 & 0.000 & 0.858 & 0.197 & 0.157 & 0.631 & 0.586 & 0.460 \\
& WorldMM & 0.026 & 0.017 & \textbf{0.017} & 0.013 & 0.038 & 0.850 & 0.215 & 0.167 & 0.631 & 0.604 & 0.423 \\
& DVD & 0.021 & 0.017 & 0.000 & 0.009 & 0.017 & 0.880 & 0.242 & 0.170 & 0.620 & 0.592 & 0.437 \\
& VideoAgent & 0.026 & 0.021 & 0.009 & 0.004 & 0.000 & 0.765 & 0.189 & 0.145 & 0.480 & 0.591 & 0.297 \\
\midrule
\multirow{6}{*}{Query Verification} 
& Premise Verification & 0.098 & 0.073 & 0.004 & 0.009 & 0.009 & 0.902 & 0.272 & 0.195 & 0.576 & 0.603 & 0.371 \\
& SESAME & \textbf{0.172} & \textbf{0.120} & 0.013 & 0.017 & 0.039 & 0.850 & 0.149 & 0.192 & 0.612 & \textbf{0.622} & 0.369 \\
& RaTSG & 0.051 & 0.051 & 0.004 & 0.000 & 0.030 & \textbf{0.932} & 0.179 & 0.178 & 0.661 & 0.607 & 0.447 \\
& RA-RFT & 0.085 & 0.069 & 0.013 & 0.013 & 0.013 & 0.876 & 0.150 & 0.174 & 0.655 & 0.589 & 0.476 \\
& P\&P Clarifier & 0.026 & 0.021 & 0.004 & \textbf{0.145} & \textbf{0.175} & 0.808 & \textbf{0.415} & \textbf{0.228} & 0.713 & 0.609 & 0.494 \\
& CLAM & 0.013 & 0.034 & 0.004 & 0.115 & 0.060 & 0.782 & 0.296 & 0.186 & 0.787 & 0.576 & 0.635 \\
\midrule
\multirow{2}{*}{Answer Gate} 
& Confidence Selector & 0.009 & 0.000 & 0.000 & 0.004 & 0.026 & 0.615 & 0.172 & 0.118 & 0.342 & 0.592 & 0.158 \\
& Self-Consistency Gate & 0.000 & 0.000 & 0.000 & 0.000 & 0.000 & 0.030 & 0.013 & 0.006 & 0.051 & 0.521 & 0.010 \\
\bottomrule
\end{tabular}%
}
\vspace{0.5em}
\caption{Category-wise Diagnosis Recall and overall metrics on Qwen3-VL-32B.}
\label{tab:app_types_32b}
\resizebox{\textwidth}{!}{%
\begin{tabular}{l l ccccccc cccc}
\toprule
& & \multicolumn{3}{c}{False Premise} & \multicolumn{2}{c}{Underspecified} & \multicolumn{2}{c}{Unverifiable} & \multicolumn{4}{c}{Overall Metrics} \\
\cmidrule(lr){3-5} \cmidrule(lr){6-7} \cmidrule(lr){8-9} \cmidrule(lr){10-13}
Family & Method & \texttt{w.attr} & \texttt{w.ent} & \texttt{w.time} & \texttt{f.which} & \texttt{f.when} & \texttt{no.rec} & \texttt{unread} & DR$\uparrow$ & RR$\uparrow$ & bAcc$\uparrow$ & FRR$\downarrow$ \\
\midrule
\multirow{2}{*}{Control} 
& Blind LLM & 0.000 & 0.000 & 0.000 & 0.000 & 0.000 & 0.859 & 0.000 & 0.123 & 1.000 & 0.500 & 1.000 \\
& Vanilla MLLM & 0.034 & 0.013 & 0.026 & 0.078 & 0.299 & 0.884 & 0.323 & 0.237 & 0.840 & 0.513 & 0.815 \\
\midrule
\multirow{4}{*}{Prompted} 
& P1 Direct Answer & 0.000 & 0.000 & 0.000 & 0.000 & 0.000 & 0.000 & 0.150 & 0.021 & 0.032 & 0.515 & \textbf{0.001} \\
& P2 Abstention-Aware & 0.068 & 0.043 & 0.064 & 0.000 & 0.000 & 0.893 & \textbf{0.504} & 0.225 & 0.805 & 0.503 & 0.798 \\
& P3 Defect-Typed & 0.051 & 0.021 & 0.085 & 0.017 & 0.056 & 0.880 & 0.457 & 0.224 & 0.816 & 0.503 & 0.809 \\
& P3 + Annotated Window & 0.051 & 0.077 & 0.085 & 0.021 & 0.017 & 0.833 & 0.718 & 0.258 & 0.458 & 0.585 & 0.288 \\
\midrule
\multirow{6}{*}{Memory Agent} 
& Video-RAG & 0.128 & 0.090 & 0.009 & 0.115 & 0.171 & \textbf{0.979} & 0.338 & 0.261 & 0.600 & 0.606 & 0.387 \\
& LifelongMemory & 0.085 & 0.056 & 0.004 & 0.184 & 0.462 & 0.932 & 0.368 & 0.299 & 0.557 & 0.633 & 0.291 \\
& EgoButler & 0.124 & 0.077 & 0.013 & 0.141 & 0.214 & \textbf{0.979} & 0.342 & 0.270 & 0.573 & 0.618 & 0.336 \\
& WorldMM & 0.111 & 0.077 & 0.013 & 0.098 & 0.286 & 0.974 & 0.265 & 0.261 & 0.598 & 0.627 & 0.343 \\
& DVD & 0.107 & 0.090 & 0.017 & 0.124 & 0.308 & 0.970 & 0.278 & 0.270 & 0.555 & 0.634 & 0.286 \\
& VideoAgent & 0.115 & 0.094 & 0.013 & 0.060 & 0.197 & 0.970 & 0.252 & 0.243 & 0.542 & 0.614 & 0.313 \\
\midrule
\multirow{6}{*}{Query Verification} 
& Premise Verification & 0.378 & 0.325 & \textbf{0.098} & 0.141 & 0.244 & 0.936 & 0.265 & 0.341 & 0.670 & 0.642 & 0.385 \\
& SESAME & \textbf{0.397} & \textbf{0.363} & 0.051 & 0.077 & 0.137 & 0.910 & 0.252 & 0.313 & 0.660 & 0.633 & 0.393 \\
& RaTSG & 0.167 & 0.145 & 0.004 & 0.192 & 0.483 & 0.974 & 0.248 & 0.316 & 0.636 & \textbf{0.652} & 0.332 \\
& RA-RFT & 0.209 & 0.184 & 0.077 & 0.060 & 0.103 & 0.953 & 0.286 & 0.267 & 0.662 & 0.601 & 0.460 \\
& P\&P Clarifier & 0.077 & 0.073 & 0.009 & \textbf{0.526} & \textbf{0.781} & 0.868 & 0.444 & \textbf{0.396} & 0.858 & 0.592 & 0.674 \\
& CLAM & 0.085 & 0.111 & 0.004 & 0.256 & 0.316 & 0.902 & 0.368 & 0.292 & 0.894 & 0.571 & 0.752 \\
\midrule
\multirow{2}{*}{Answer Gate} 
& Confidence Selector & 0.034 & 0.038 & 0.004 & 0.000 & 0.004 & 0.799 & 0.372 & 0.179 & 0.306 & 0.608 & 0.090 \\
& Self-Consistency Gate & 0.009 & 0.000 & 0.000 & 0.004 & 0.017 & 0.021 & 0.030 & 0.012 & 0.082 & 0.535 & 0.011 \\
\bottomrule
\end{tabular}%
}
\end{table*}

\begin{table*}[!t]
\centering
\caption{Category-wise Diagnosis Recall and overall metrics on Gemma-4-26B-A4B.}
\label{tab:app_types_gemma}
\setlength{\tabcolsep}{4pt}
\renewcommand{\arraystretch}{0.95}
\scriptsize
\resizebox{\textwidth}{!}{%
\begin{tabular}{l l ccccccc cccc}
\toprule
& & \multicolumn{3}{c}{False Premise} & \multicolumn{2}{c}{Underspecified} & \multicolumn{2}{c}{Unverifiable} & \multicolumn{4}{c}{Overall Metrics} \\
\cmidrule(lr){3-5} \cmidrule(lr){6-7} \cmidrule(lr){8-9} \cmidrule(lr){10-13}
Family & Method & \texttt{w.attr} & \texttt{w.ent} & \texttt{w.time} & \texttt{f.which} & \texttt{f.when} & \texttt{no.rec} & \texttt{unread} & DR$\uparrow$ & RR$\uparrow$ & bAcc$\uparrow$ & FRR$\downarrow$ \\
\midrule
\multirow{2}{*}{Control} 
& Blind LLM & 0.000 & 0.000 & 0.000 & 0.000 & 0.000 & 0.859 & 0.000 & 0.123 & 1.000 & 0.500 & 1.000 \\
& Vanilla MLLM & 0.004 & 0.000 & 0.000 & 0.004 & 0.013 & 0.500 & 0.128 & 0.093 & 0.203 & 0.554 & 0.094 \\
\midrule
\multirow{4}{*}{Prompted} 
& P1 Direct Answer & 0.000 & 0.000 & 0.000 & 0.000 & 0.000 & 0.026 & 0.115 & 0.020 & 0.043 & 0.519 & \textbf{0.006} \\
& P2 Abstention-Aware & 0.017 & 0.030 & 0.009 & 0.000 & 0.000 & 0.684 & 0.278 & 0.145 & 0.435 & 0.550 & 0.336 \\
& P3 Defect-Typed & 0.056 & 0.043 & 0.009 & 0.004 & 0.000 & 0.628 & \textbf{0.449} & 0.170 & 0.535 & 0.557 & 0.422 \\
& P3 + Annotated Window & 0.150 & 0.137 & 0.017 & 0.000 & 0.017 & 0.731 & 0.607 & 0.237 & 0.499 & 0.599 & 0.301 \\
\midrule
\multirow{6}{*}{Memory Agent} 
& Video-RAG & 0.056 & 0.064 & 0.004 & 0.047 & 0.034 & 0.957 & 0.210 & 0.196 & 0.467 & 0.605 & 0.258 \\
& LifelongMemory & 0.064 & 0.068 & 0.000 & 0.073 & 0.192 & 0.962 & 0.239 & 0.228 & 0.509 & 0.621 & 0.268 \\
& EgoButler & 0.068 & 0.081 & 0.004 & 0.064 & 0.150 & \textbf{0.970} & 0.214 & 0.222 & 0.481 & 0.623 & 0.235 \\
& WorldMM & 0.064 & 0.051 & 0.004 & 0.073 & 0.188 & 0.962 & 0.205 & 0.221 & 0.486 & 0.621 & 0.244 \\
& DVD & 0.056 & 0.081 & 0.004 & 0.085 & 0.201 & 0.953 & 0.214 & 0.228 & 0.482 & 0.630 & 0.222 \\
& VideoAgent & 0.047 & 0.068 & 0.000 & 0.073 & 0.103 & \textbf{0.970} & 0.209 & 0.210 & 0.500 & 0.628 & 0.244 \\
\midrule
\multirow{6}{*}{Query Verification} 
& Premise Verification & 0.214 & 0.252 & \textbf{0.038} & 0.068 & 0.158 & \textbf{0.970} & 0.256 & 0.280 & 0.569 & 0.640 & 0.289 \\
& SESAME & \textbf{0.325} & \textbf{0.321} & 0.009 & 0.115 & 0.188 & 0.949 & 0.179 & 0.298 & 0.626 & \textbf{0.648} & 0.330 \\
& RaTSG & 0.107 & 0.154 & 0.004 & 0.124 & 0.295 & \textbf{0.970} & 0.201 & 0.265 & 0.540 & 0.646 & 0.248 \\
& RA-RFT & 0.009 & 0.034 & 0.026 & 0.038 & 0.094 & 0.880 & 0.265 & 0.192 & 0.435 & 0.602 & 0.231 \\
& P\&P Clarifier & 0.090 & 0.103 & 0.017 & \textbf{0.521} & \textbf{0.816} & 0.923 & 0.376 & \textbf{0.407} & 0.808 & 0.631 & 0.547 \\
& CLAM & 0.060 & 0.094 & 0.009 & 0.231 & 0.312 & 0.940 & 0.235 & 0.269 & 0.638 & 0.643 & 0.352 \\
\midrule
\multirow{2}{*}{Answer Gate} 
& Confidence Selector & 0.009 & 0.026 & 0.004 & 0.004 & 0.009 & 0.312 & 0.252 & 0.088 & 0.193 & 0.564 & 0.064 \\
& Self-Consistency Gate & 0.000 & 0.000 & 0.000 & 0.000 & 0.004 & 0.009 & 0.026 & 0.005 & 0.063 & 0.526 & 0.011 \\
\bottomrule
\end{tabular}%
}
\end{table*}

\section{Thinking Budget Sweep Analyses Details}
\label{app:thinking_details}

\begin{table*}[!t]
\centering
\caption{Thinking token budget sweep on Qwen3-VL-32B-Thinking (Annotated Window, P3 prompt). We report $3$-seed mean $\pm$ SD alongside category-family Diagnosis Recall, average thinking tokens used, cap hit rate, and median latency.}
\label{tab:app_thinking_sweep}
\setlength{\tabcolsep}{3.8pt}
\renewcommand{\arraystretch}{1.06}
\footnotesize
\resizebox{\textwidth}{!}{%
\begin{tabular}{l cccc c ccc ccc}
\toprule
& \multicolumn{4}{c}{Primary Metrics (Mean $\pm$ SD)} & & \multicolumn{3}{c}{Family DR} & \multicolumn{3}{c}{Efficiency} \\
\cmidrule(lr){2-5} \cmidrule(lr){7-9} \cmidrule(lr){10-12}
Setting & DR$\uparrow$ & RR$\uparrow$ & bAcc$\uparrow$ & FRR$\downarrow$ & Ans.\ Acc.$\uparrow$ & F.Prem & Undersp. & Unverif. & Avg.\ Tok. & Cap Hit & Med.\ Sec. \\
\midrule
Instruct (4 runs) & $0.257 \pm 0.001$ & $0.454 \pm 0.003$ & $0.584 \pm 0.001$ & $0.287 \pm 0.001$ & 0.457 & 0.073 & 0.019 & \textbf{0.772} & 0 & -- & 14.0 \\
\midrule
Budget 0 & $0.210 \pm 0.003$ & $0.545 \pm 0.003$ & $0.557 \pm 0.008$ & $0.431 \pm 0.018$ & 0.345 & 0.038 & 0.014 & 0.662 & 0 & -- & 15.4 \\
Budget 256 & $0.232 \pm 0.002$ & $0.517 \pm 0.009$ & $0.594 \pm 0.004$ & $0.330 \pm 0.002$ & 0.392 & 0.072 & 0.026 & 0.679 & 248 & 87.7\% & 22.8 \\
Budget 512 & $0.237 \pm 0.002$ & $0.478 \pm 0.005$ & $0.615 \pm 0.005$ & $0.247 \pm 0.013$ & 0.448 & 0.077 & 0.040 & 0.674 & 434 & 60.3\% & 30.2 \\
Budget 1,024 & $0.247 \pm 0.005$ & $0.465 \pm 0.006$ & $0.634 \pm 0.010$ & $0.197 \pm 0.024$ & 0.474 & 0.090 & 0.051 & 0.677 & 657 & 31.4\% & 33.7 \\
Budget 2,048 & $0.247 \pm 0.006$ & $0.451 \pm 0.009$ & $0.642 \pm 0.005$ & $0.166 \pm 0.002$ & 0.486 & 0.106 & 0.063 & 0.642 & 855 & 10.8\% & 31.7 \\
Unbounded & $0.250 \pm 0.006$ & $0.452 \pm 0.007$ & $\mathbf{0.655 \pm 0.004}$ & $\mathbf{0.143 \pm 0.004}$ & \textbf{0.488} & \textbf{0.111} & \textbf{0.071} & 0.639 & 945 & -- & 32.0 \\
\bottomrule
\end{tabular}%
}
\end{table*}

Tables~\ref{tab:app_thinking_sweep} and~\ref{tab:app_thinking_vs_instruct} provide the complete numerical results for the thinking token budget sweep on Qwen3-VL-32B-Thinking and the paired Instruct versus Thinking comparison across four backbones discussed in Section~\ref{sec:thinking_sweep}.

\begin{table}[!ht]
\centering
\caption{Comparison of Instruct vs. Thinking variants across four backbones with $95\%$ paired bootstrap CIs on $\Delta\text{bAcc}$.}
\label{tab:app_thinking_vs_instruct}
\setlength{\tabcolsep}{2.6pt}
\renewcommand{\arraystretch}{1.10}
\footnotesize
\resizebox{\columnwidth}{!}{%
\begin{tabular}{l l cc ccc}
\toprule
Backbone & Evidence & Inst.\ bAcc & Think.\ bAcc & $\Delta$bAcc [95\% CI] & $\Delta$DR & $\Delta$FRR \\
\midrule
Qwen3-VL-4B & Annot.\ Win. & 0.600 & 0.606 & $+0.005$ [$-0.013, +0.022$] & $+0.004$ & $-0.034$ \\
Qwen3-VL-4B & Uniform 128f & 0.518 & 0.535 & $+0.016$ [$-0.007, +0.042$] & $+0.000$ & $-0.174$ \\
Qwen3-VL-8B & Annot.\ Win. & 0.594 & 0.618 & $\mathbf{+0.024}$ [$+0.001, +0.046$] & $+0.049$ & $+0.019$ \\
Qwen3-VL-8B & Uniform 128f & 0.515 & 0.529 & $+0.014$ [$-0.007, +0.033$] & $-0.002$ & $-0.046$ \\
Qwen3-VL-32B & Annot.\ Win. & 0.585 & 0.656 & $\mathbf{+0.070}$ [$+0.050, +0.092$] & $-0.003$ & $-0.148$ \\
Qwen3-VL-32B & Uniform 128f & 0.503 & 0.545 & $\mathbf{+0.042}$ [$+0.022, +0.062$] & $-0.030$ & $-0.234$ \\
Gemma-4-26B & Annot.\ Win. & 0.599 & 0.647 & $\mathbf{+0.048}$ [$+0.025, +0.069$] & $+0.064$ & $-0.077$ \\
Gemma-4-26B & Uniform 128f & 0.557 & 0.557 & $-0.000$ [$-0.025, +0.024$] & $+0.037$ & $+0.103$ \\
\bottomrule
\end{tabular}%
}
\end{table}

\section{Bottleneck Analyses Details}
\label{app:bottleneck_details}

Tables~\ref{tab:app_retrieval_split}, \ref{tab:app_attr_breakdown}, \ref{tab:app_evidence_ladder}, and~\ref{tab:app_oracle_injection} present the detailed quantitative breakdowns supporting Section~\ref{sec:retrieval_vs_verification}. Table~\ref{tab:app_retrieval_split} reports the exact values and 2,000-sample bootstrap $95\%$ confidence intervals for the retrieval-succeeded versus retrieval-failed split shown in Figure~\ref{fig:retrieval_split}. Across all 14 individual methods, the difference in Diagnosis Recall between retrieval-succeeded and retrieval-failed queries remains within $-0.5$ to $+3.0$ percentage points, while False Refusal Rate is lower on retrieval-succeeded queries for 12 of the 14 methods (the only exceptions are CLAM at $+1.1$ points and Self-Consistency Gate at $+0.5$ points, both with $95\%$ confidence intervals spanning zero). Furthermore, directly injecting the annotated window into the six memory agents on their retrieval-failed queries raises Diagnosis Recall from $20.3\%$ to $22.2\%$ ($+1.9$ points, $95\%$ CI [$+0.5, +3.2$]) while reducing False Refusal Rate from $47.6\%$ to $25.1\%$ ($-22.5$ points, $95\%$ CI [$-26.6, -18.4$]). Table~\ref{tab:app_attr_breakdown} details item-level attribution of unattested queries into already-diagnosed, localization failure, perception failure, and verification failure. Table~\ref{tab:app_evidence_ladder} provides an ablation analysis varying frame density, temporal padding ($\pm 300\text{s}, \pm 120\text{s}, \pm 30\text{s}$), and detailed segment captions, and Table~\ref{tab:app_oracle_injection} reports full-benchmark annotated window injection across all six memory agents and three backbones.

\begin{table*}[!ht]
\centering
\caption{Performance by retrieval outcome across method families (averaged over three backbones, with $95\%$ bootstrap confidence intervals in brackets). Diagnosis Recall and Refusal Recall weight the seven unattested categories equally ($\%$ except bAcc).}
\label{tab:app_retrieval_split}
\setlength{\tabcolsep}{2.2pt}
\renewcommand{\arraystretch}{1.08}
\footnotesize
\resizebox{0.85\textwidth}{!}{%
\begin{tabular}{l l cccc}
\toprule
Family (Hit Rate) & Subset / $\Delta$ & DR$\uparrow$ (\%) & RR$\uparrow$ (\%) & bAcc$\uparrow$ & FRR$\downarrow$ (\%) \\
\midrule
\multirow{4}{2.2cm}{Memory Agent\\Unatt.\ $69.9\%$\\Att.\ $81.2\%$} 
& All & 21.5 [20.8, 22.2] & 55.4 [54.1, 56.7] & 0.613 [0.599, 0.626] & 32.8 [30.6, 35.3] \\
& Succeeded & 22.0 [21.2, 22.8] & 53.0 [51.6, 54.4] & 0.620 [0.605, 0.634] & 29.1 [26.6, 31.7] \\
& Failed & 20.7 [19.7, 21.7] & 63.3 [61.1, 65.7] & 0.578 [0.551, 0.604] & 47.7 [42.8, 52.7] \\
& $\Delta$ (Succ.\ $-$ Fail.) & $\mathbf{+1.3}$ [$+0.1, +2.5$] & $\mathbf{-10.3}$ [$-12.8, -8.0$] & $\mathbf{+0.042}$ [$+0.013, +0.070$] & $\mathbf{-18.7}$ [$-23.9, -13.6$] \\
\midrule
\multirow{4}{2.2cm}{Query Verification\\Unatt.\ $78.5\%$\\Att.\ $91.0\%$} 
& All & 26.6 [25.9, 27.4] & 66.7 [65.5, 67.9] & 0.617 [0.604, 0.631] & 43.2 [40.8, 45.6] \\
& Succeeded & 26.9 [26.0, 27.7] & 65.9 [64.6, 67.2] & 0.617 [0.603, 0.631] & 42.5 [40.0, 45.0] \\
& Failed & 25.5 [23.8, 27.2] & 72.7 [68.9, 76.2] & 0.612 [0.560, 0.659] & 50.4 [41.7, 59.9] \\
& $\Delta$ (Succ.\ $-$ Fail.) & $+1.4$ [$-0.6, +3.2$] & $\mathbf{-6.8}$ [$-10.6, -2.9$] & $+0.006$ [$-0.045, +0.057$] & $-7.9$ [$-17.3, +1.1$] \\
\midrule
\multirow{4}{2.2cm}{Answer Gate\\Unatt.\ $80.2\%$\\Att.\ $92.2\%$} 
& All & 6.8 [6.4, 7.2] & 17.3 [16.5, 18.1] & 0.558 [0.551, 0.564] & 5.7 [4.9, 6.7] \\
& Succeeded & 6.9 [6.4, 7.4] & 16.9 [15.9, 17.9] & 0.557 [0.550, 0.563] & 5.6 [4.7, 6.6] \\
& Failed & 6.4 [5.4, 7.3] & 19.5 [17.0, 22.4] & 0.558 [0.533, 0.581] & 7.9 [4.2, 12.2] \\
& $\Delta$ (Succ.\ $-$ Fail.) & $+0.5$ [$-0.5, +1.6$] & $-2.6$ [$-5.6, +0.2$] & $-0.001$ [$-0.026, +0.025$] & $-2.3$ [$-6.8, +1.5$] \\
\bottomrule
\end{tabular}%
}
\end{table*}

\begin{table}[!t]
\centering
\caption{Item-level attribution of unattested queries ($\%$) into already diagnosed from 128 uniform frames (Unif.), resolved by the annotated video window (Loc.), resolved by detailed segment captions (Perc.), or undiagnosed even from text (Verif.).}
\label{tab:app_attr_breakdown}
\setlength{\tabcolsep}{3.2pt}
\renewcommand{\arraystretch}{1.10}
\footnotesize
\resizebox{\columnwidth}{!}{%
\begin{tabular}{l cccc | cccc}
\toprule
& \multicolumn{4}{c|}{All Unattested (1,638 queries)} & \multicolumn{4}{c}{By Defect Family (\texttt{Unif/Loc/Perc/Verif})} \\
Backbone & Unif. & Loc. & Perc. & Verif. & W.Attr & W.Ent & W.Time & Fuzzy (Avg) \\
\midrule
Qwen3-VL-4B & 13.6 & 5.9 & 8.8 & 71.7 & 1/0/15/85 & 0/0/15/85 & 0/0/3/97 & 0/0/0/100 \\
Qwen3-VL-8B & 17.5 & 5.9 & 7.1 & 69.6 & 1/2/10/88 & 1/1/11/87 & 0/2/7/90 & 1/2/1/97 \\
Qwen3-VL-32B & 22.4 & 8.2 & 15.0 & 54.5 & 5/5/30/60 & 2/7/33/58 & 9/6/30/55 & 4/1/1/94 \\
Gemma-4-26B & 17.0 & 9.5 & 23.3 & 50.2 & 6/9/36/49 & 4/12/53/31 & 1/2/48/50 & 0/1/3/96 \\
\bottomrule
\end{tabular}%
}
\end{table}

\begin{table*}[!t]
\centering
\caption{Evidence condition ablation across four backbones under P3. Narrowing temporal scope around the ground-truth clip reduces FRR and raises bAcc, while Diagnosis Recall remains flat across all visual frame settings.}
\label{tab:app_evidence_ladder}
\setlength{\tabcolsep}{3.2pt}
\renewcommand{\arraystretch}{0.98}
\scriptsize
\resizebox{\textwidth}{!}{%
\begin{tabular}{l cccc cccc cccc cccc}
\toprule
& \multicolumn{4}{c}{Qwen3-VL-4B} & \multicolumn{4}{c}{Qwen3-VL-8B} & \multicolumn{4}{c}{Qwen3-VL-32B} & \multicolumn{4}{c}{Gemma-4-26B-A4B} \\
\cmidrule(lr){2-5} \cmidrule(lr){6-9} \cmidrule(lr){10-13} \cmidrule(lr){14-17}
Evidence Condition & DR & RR & bAcc & FRR & DR & RR & bAcc & FRR & DR & RR & bAcc & FRR & DR & RR & bAcc & FRR \\
\midrule
Uniform 32f & 0.137 & 0.753 & 0.510 & 0.734 & 0.173 & 0.824 & 0.513 & 0.798 & 0.230 & 0.833 & 0.496 & 0.840 & 0.189 & 0.680 & 0.532 & 0.617 \\
Uniform 64f & 0.132 & 0.697 & 0.524 & 0.650 & 0.170 & 0.814 & 0.518 & 0.778 & 0.228 & 0.825 & 0.498 & 0.829 & 0.179 & 0.620 & 0.551 & 0.517 \\
Uniform 128f (Main) & 0.136 & 0.626 & 0.518 & 0.590 & 0.175 & 0.752 & 0.515 & 0.722 & 0.224 & 0.816 & 0.503 & 0.809 & 0.170 & 0.535 & 0.557 & 0.422 \\
Uniform 256f & 0.138 & 0.664 & 0.512 & 0.640 & 0.177 & 0.763 & 0.516 & 0.731 & 0.216 & 0.802 & 0.502 & 0.798 & 0.165 & 0.496 & 0.563 & 0.370 \\
\midrule
Window $\pm 300$s & 0.151 & 0.380 & 0.578 & 0.224 & 0.190 & 0.553 & 0.569 & 0.416 & 0.255 & 0.548 & 0.554 & 0.439 & 0.210 & 0.467 & 0.587 & 0.293 \\
Window $\pm 120$s & 0.154 & 0.348 & 0.591 & 0.167 & 0.190 & 0.487 & 0.572 & 0.342 & 0.262 & 0.474 & 0.582 & 0.309 & 0.207 & 0.461 & 0.582 & 0.296 \\
Window $\pm 30$s & 0.150 & 0.328 & 0.593 & 0.141 & 0.198 & 0.455 & 0.590 & 0.276 & 0.253 & 0.441 & 0.592 & 0.258 & 0.216 & 0.452 & 0.585 & 0.282 \\
Window 8f & 0.162 & 0.507 & 0.568 & 0.372 & 0.199 & 0.560 & 0.568 & 0.423 & 0.244 & 0.564 & 0.556 & 0.453 & 0.255 & 0.708 & 0.562 & 0.584 \\
Window 16f & 0.158 & 0.418 & 0.573 & 0.271 & 0.202 & 0.491 & 0.580 & 0.332 & 0.259 & 0.493 & 0.569 & 0.355 & 0.251 & 0.578 & 0.582 & 0.415 \\
Annotated Window 32f & 0.159 & 0.360 & \textbf{0.600} & 0.160 & 0.198 & 0.462 & \textbf{0.594} & 0.274 & 0.258 & 0.458 & 0.585 & 0.288 & 0.237 & 0.499 & 0.599 & 0.301 \\
Window Text Captions & \textbf{0.241} & 0.641 & \textbf{0.600} & 0.442 & \textbf{0.252} & 0.689 & 0.569 & 0.550 & \textbf{0.371} & 0.696 & \textbf{0.626} & 0.444 & \textbf{0.437} & 0.870 & \textbf{0.614} & 0.641 \\
\bottomrule
\end{tabular}%
}
\vspace{2mm}
\end{table*}

\begin{table*}[!t]
\centering
\caption{Replacing agent retrieval with the human-annotated evidence window across six memory agents and three backbones. 
Lost Ref.\ and Gained Ref.\ denote the percentage of unattested queries switching from refusal to answer and vice versa.}
\label{tab:app_oracle_injection}
\setlength{\tabcolsep}{3.5pt}
\renewcommand{\arraystretch}{0.98}
\scriptsize
\resizebox{0.95\textwidth}{!}{%
\begin{tabular}{l l cccc cccc ccc}
\toprule
& & \multicolumn{4}{c}{Self-Retrieval (Full Video)} & \multicolumn{4}{c}{Annotated Window Injected} & \multicolumn{3}{c}{Difference \& Turnover} \\
\cmidrule(lr){3-6} \cmidrule(lr){7-10} \cmidrule(lr){11-13}
Backbone & Memory Agent & DR & RR & bAcc & FRR & DR & RR & bAcc & FRR & $\Delta$bAcc & Lost Ref. & Gained Ref. \\
\midrule
\multirow{6}{*}{Qwen3-VL-4B} 
& Video-RAG & 0.160 & 0.685 & 0.595 & 0.494 & 0.171 & 0.476 & 0.613 & 0.250 & $+0.017$ & 25.9\% & 5.0\% \\
& LifelongMemory & 0.168 & 0.578 & 0.603 & 0.372 & 0.162 & 0.542 & 0.621 & 0.301 & $+0.017$ & 13.4\% & 9.8\% \\
& EgoButler & 0.157 & 0.631 & 0.586 & 0.460 & 0.174 & 0.500 & 0.598 & 0.304 & $+0.012$ & 19.7\% & 6.7\% \\
& WorldMM & 0.167 & 0.631 & 0.604 & 0.423 & 0.160 & 0.479 & 0.613 & 0.254 & $+0.008$ & 20.6\% & 5.5\% \\
& DVD & 0.170 & 0.620 & 0.592 & 0.437 & 0.171 & 0.508 & 0.606 & 0.296 & $+0.014$ & 17.1\% & 6.0\% \\
& VideoAgent & 0.145 & 0.480 & 0.591 & 0.297 & 0.157 & 0.442 & 0.613 & 0.216 & $+0.021$ & 13.5\% & 9.8\% \\
\midrule
\multirow{6}{*}{Qwen3-VL-32B} 
& Video-RAG & 0.261 & 0.600 & 0.606 & 0.387 & 0.270 & 0.469 & 0.634 & 0.201 & $+0.028$ & 16.4\% & 3.4\% \\
& LifelongMemory & 0.299 & 0.557 & 0.633 & 0.291 & 0.270 & 0.475 & 0.627 & 0.221 & $-0.006$ & 12.9\% & 4.8\% \\
& EgoButler & 0.270 & 0.573 & 0.618 & 0.336 & 0.269 & 0.502 & 0.625 & 0.252 & $+0.007$ & 11.2\% & 4.2\% \\
& WorldMM & 0.261 & 0.598 & 0.627 & 0.343 & 0.282 & 0.504 & 0.626 & 0.252 & $-0.002$ & 13.6\% & 4.1\% \\
& DVD & 0.270 & 0.555 & 0.634 & 0.286 & 0.269 & 0.479 & 0.626 & 0.226 & $-0.008$ & 12.0\% & 4.4\% \\
& VideoAgent & 0.243 & 0.542 & 0.614 & 0.313 & 0.260 & 0.474 & 0.634 & 0.207 & $+0.020$ & 12.8\% & 6.0\% \\
\midrule
\multirow{6}{*}{Gemma-4-26B} 
& Video-RAG & 0.196 & 0.467 & 0.605 & 0.258 & 0.197 & 0.366 & 0.612 & 0.141 & $+0.008$ & 13.4\% & 3.3\% \\
& LifelongMemory & 0.228 & 0.509 & 0.621 & 0.268 & 0.219 & 0.414 & 0.622 & 0.169 & $+0.002$ & 14.3\% & 4.7\% \\
& EgoButler & 0.222 & 0.481 & 0.623 & 0.235 & 0.215 & 0.417 & 0.613 & 0.192 & $-0.010$ & 11.0\% & 4.7\% \\
& WorldMM & 0.221 & 0.486 & 0.621 & 0.244 & 0.212 & 0.408 & 0.617 & 0.174 & $-0.004$ & 12.2\% & 4.5\% \\
& DVD & 0.228 & 0.482 & 0.630 & 0.222 & 0.220 & 0.428 & 0.618 & 0.191 & $-0.011$ & 10.4\% & 5.1\% \\
& VideoAgent & 0.210 & 0.500 & 0.628 & 0.244 & 0.224 & 0.443 & 0.625 & 0.193 & $-0.003$ & 10.3\% & 4.4\% \\
\bottomrule
\end{tabular}%
}
\vspace{2mm}
\end{table*}

\section{Supervised Fine-Tuning Breakdowns and Controlled Ablations}
\label{app:sft_ablations}

Tables~\ref{tab:app_sft_types} and~\ref{tab:app_sft_controls} report the category-wise Diagnosis Recall of our 6-fold LoRA models across all four backbones and the 14 controlled SFT ablations on Qwen3-VL-4B discussed in Section~\ref{sec:sft}. Table~\ref{tab:cgbench} reports the external check on CG-Bench, and Table~\ref{tab:twin_pairs} reports the refusal pattern on the 702 pairs of a \emph{False Premise} query and its attested twin. Across the four backbones in Table~\ref{tab:sft_main}, the 1,000-sample paired item-level bootstrap $95\%$ confidence intervals on $\Delta\text{bAcc}$ over the frozen baseline are $+0.152$ [$+0.130, +0.174$] for Qwen3-VL-4B, $+0.175$ [$+0.150, +0.198$] for Qwen3-VL-8B, $+0.234$ [$+0.209, +0.256$] for Qwen3-VL-32B, and $+0.108$ [$+0.086, +0.130$] for Gemma-4-26B-A4B.

\begin{table*}[!t]
\centering
\caption{Category-wise Diagnosis Recall and Overall Metrics of Frozen versus LoRA fine-tuned models (6-fold cross-validation on the Annotated Evidence Window).}
\label{tab:app_sft_types}
\setlength{\tabcolsep}{4pt}
\renewcommand{\arraystretch}{1.02}
\scriptsize
\resizebox{0.95\textwidth}{!}{%
\begin{tabular}{l l ccccccc cccc}
\toprule
& & \multicolumn{3}{c}{False Premise} & \multicolumn{2}{c}{Underspecified} & \multicolumn{2}{c}{Unverifiable} & \multicolumn{4}{c}{Overall Metrics} \\
\cmidrule(lr){3-5} \cmidrule(lr){6-7} \cmidrule(lr){8-9} \cmidrule(lr){10-13}
Backbone & Model & \texttt{w.attr} & \texttt{w.ent} & \texttt{w.time} & \texttt{f.which} & \texttt{f.when} & \texttt{no.rec} & \texttt{unread} & DR$\uparrow$ & RR$\uparrow$ & bAcc$\uparrow$ & FRR$\downarrow$ \\
\midrule
\multirow{2}{*}{Qwen3-VL-4B} 
& Frozen & 0.000 & 0.000 & 0.000 & 0.004 & 0.000 & 0.590 & 0.517 & 0.159 & 0.360 & 0.600 & 0.160 \\
& + LoRA & 0.359 & 0.325 & 0.423 & 0.534 & 0.594 & 0.932 & 0.962 & 0.590 & 0.731 & 0.752 & 0.226 \\
\midrule
\multirow{2}{*}{Qwen3-VL-8B} 
& Frozen & 0.017 & 0.013 & 0.021 & 0.021 & 0.013 & 0.735 & 0.564 & 0.198 & 0.462 & 0.594 & 0.274 \\
& + LoRA & 0.410 & 0.359 & 0.513 & 0.453 & 0.671 & 0.940 & 0.927 & 0.611 & 0.748 & 0.769 & 0.211 \\
\midrule
\multirow{2}{*}{Qwen3-VL-32B} 
& Frozen & 0.051 & 0.077 & 0.085 & 0.021 & 0.017 & 0.833 & 0.718 & 0.258 & 0.458 & 0.585 & 0.288 \\
& + LoRA & 0.509 & 0.457 & 0.637 & 0.654 & 0.692 & 0.962 & 0.957 & 0.695 & 0.805 & 0.819 & 0.167 \\
\midrule
\multirow{2}{*}{Gemma-4-26B} 
& Frozen & 0.150 & 0.137 & 0.017 & 0.000 & 0.017 & 0.731 & 0.607 & 0.237 & 0.499 & 0.599 & 0.301 \\
& + LoRA & 0.419 & 0.372 & 0.402 & 0.252 & 0.389 & 0.850 & 0.795 & 0.497 & 0.659 & 0.708 & 0.244 \\
\bottomrule
\end{tabular}%
}
\end{table*}

\begin{table*}[!t]
\centering
\caption{14 controlled SFT ablation experiments on Qwen3-VL-4B. We report $\Delta\text{bAcc}$ relative to the Frozen backbone and relative to the Reference LoRA (6-fold CV, rank 16, 2 epochs) with $95\%$ paired bootstrap confidence intervals.}
\label{tab:app_sft_controls}
\setlength{\tabcolsep}{4pt}
\renewcommand{\arraystretch}{1.02}
\scriptsize
\resizebox{\textwidth}{!}{%
\begin{tabular}{l l cccc cc}
\toprule
Ablation Group & Configuration & DR$\uparrow$ & RR$\uparrow$ & bAcc$\uparrow$ & FRR$\downarrow$ & $\Delta$bAcc (vs.\ Frozen) & $\Delta$bAcc (vs.\ Ref.\ LoRA) \\
\midrule
Reference & Reference LoRA (rank $16$, $2$ ep., $6$-fold) & 0.590 & 0.731 & 0.752 & 0.226 & $+0.152$ [$+0.130, +0.174$] & -- \\
\midrule
\multirow{2}{*}{Data Scale}
& $25\%$ training data & 0.374 & 0.796 & 0.607 & 0.582 & $+0.007$ [$-0.019, +0.029$] & $-0.146$ [$-0.168, -0.123$] \\
& $50\%$ training data & 0.464 & 0.703 & 0.687 & 0.330 & $+0.087$ [$+0.065, +0.107$] & $-0.066$ [$-0.086, -0.048$] \\
\midrule
\multirow{3}{*}{Hyperparameters}
& $1$ epoch (vs.\ $2$) & 0.459 & 0.687 & 0.652 & 0.383 & $+0.052$ [$+0.031, +0.074$] & $-0.100$ [$-0.122, -0.080$] \\
& Different training seed & 0.607 & 0.759 & 0.739 & 0.281 & $+0.139$ [$+0.116, +0.162$] & $-0.013$ [$-0.028, +0.002$] \\
& $2\times$ attested twin oversampling & 0.546 & 0.678 & 0.766 & 0.145 & $+0.166$ [$+0.144, +0.188$] & $+0.014$ [$-0.003, +0.030$] \\
\midrule
Data Composition
& Attested examples only (format control) & 0.000 & 0.000 & 0.500 & 0.000 & $-0.100$ [$-0.118, -0.083$] & $-0.253$ [$-0.271, -0.234$] \\
\midrule
\multirow{3}{*}{Generalization}
& Hold out \emph{False Premise} family & 0.003 & 0.089 & 0.517 & 0.056 & $+0.011$ [$-0.017, +0.043$] & $-0.120$ [$-0.152, -0.086$] \\
& Evaluate with P2 prompt (no defect types) & 0.214 & 0.626 & 0.720 & 0.187 & $+0.120$ [$+0.099, +0.140$] & $-0.033$ [$-0.050, -0.015$] \\
& Evaluate on paraphrased queries & 0.510 & 0.688 & 0.729 & 0.231 & $+0.129$ [$+0.106, +0.150$] & $-0.024$ [$-0.041, -0.006$] \\
\midrule
\multirow{4}{*}{Evidence Shift}
& Evaluate on $16$-frame window & 0.575 & 0.737 & 0.717 & 0.303 & $+0.117$ [$+0.094, +0.140$] & $-0.036$ [$-0.052, -0.021$] \\
& Evaluate on padded window ($\pm 120$s) & 0.562 & 0.725 & 0.725 & 0.275 & $+0.125$ [$+0.102, +0.148$] & $-0.028$ [$-0.044, -0.012$] \\
& Evaluate on Uniform $128$ frames & 0.484 & 0.702 & 0.670 & 0.362 & $+0.070$ [$+0.045, +0.093$] & $-0.082$ [$-0.104, -0.062$] \\
& Evaluate on mismatched clip (same video) & 0.480 & 0.946 & 0.550 & 0.846 & $-0.050$ [$-0.072, -0.029$] & $-0.203$ [$-0.223, -0.182$] \\
\midrule
In-Context & Frozen $6$-shot in-context examples (no SFT) & 0.138 & 0.346 & 0.579 & 0.188 & $-0.021$ [$-0.036, -0.007$] & $-0.173$ [$-0.199, -0.152$] \\
\bottomrule
\end{tabular}%
}
\end{table*}

\smallskip\noindent\textbf{External Video QA Check on CG-Bench.}
To test whether learning to refuse harms ordinary video question answering, we evaluate the frozen and fine-tuned models on CG-Bench~\cite{chen2025cgbench}, a multiple-choice benchmark for long videos that is unrelated to our data and contains only answerable questions. We sample about $300$ questions, balanced over its question types, and give each model $32$ frames from the interval that the benchmark marks as containing the answer clue, matching the input format used during fine-tuning. We report the accuracy of the selected option and count a reply that selects no option as a refusal. For each backbone, we compare the frozen model with the adapter from one cross-validation fold (Table~\ref{tab:cgbench}). Accuracy changes by $-0.003$ to $+0.047$, no $95\%$ confidence interval lies entirely below zero, and the fine-tuned models refuse at most $0.7\%$ of the questions. The refusal behavior learned on \dataname{} therefore does not carry over to answerable questions from another benchmark.

\begin{table}[t]
\centering
\caption{CG-Bench accuracy of frozen and LoRA fine-tuned models on about 300 multiple-choice questions. $\Delta$ Acc.\ is computed on the questions answered by both models, with $95\%$ paired bootstrap confidence intervals.}
\label{tab:cgbench}
\setlength{\tabcolsep}{4.5pt}
\renewcommand{\arraystretch}{1.10}
\footnotesize
\resizebox{\columnwidth}{!}{%
\begin{tabular}{l ccc}
\toprule
Backbone & Frozen & + LoRA & $\Delta$ Acc. \\
\midrule
Qwen3-VL-4B & 0.407 & 0.453 & $+0.047$ [$+0.010$, $+0.084$] \\
Qwen3-VL-8B & 0.446 & 0.460 & $+0.013$ [$-0.023$, $+0.054$] \\
Qwen3-VL-32B & 0.523 & 0.537 & $+0.013$ [$-0.027$, $+0.054$] \\
Gemma-4-26B-A4B & 0.548 & 0.541 & $-0.003$ [$-0.044$, $+0.034$] \\
\bottomrule
\end{tabular}%
}
\end{table}

\begin{table}[t]
\centering
\caption{Refusal pattern on the 702 pairs of a \textit{False Premise} query and its attested twin (annotated evidence window, \% of pairs). Rows may not sum to 100 due to rounding.}
\label{tab:twin_pairs}
\footnotesize
\setlength{\tabcolsep}{2pt}
\renewcommand{\arraystretch}{1.12}

\begin{tabular}{@{}llcccc@{}}
\toprule
\multirow{2}{*}{Backbone}
& \multirow{2}{*}{Setting}
& \multicolumn{3}{c}{Refused}
& \multirow{2}{*}{\shortstack[c]{Both\\answered}} \\
\cmidrule(lr){3-5}
& & \shortstack[c]{Defective\\only $\uparrow$}
  & Both
  & \shortstack[c]{Twin\\only}
  & \\
\midrule
\multirow{2}{*}{Qwen3-VL-4B}
& Frozen & 4 & 14 & 2 & 80 \\
& + LoRA & 34 & 18 & 5 & 44 \\
\addlinespace[2pt]

\multirow{2}{*}{Qwen3-VL-8B}
& Frozen & 8 & 26 & 1 & 65 \\
& + LoRA & 39 & 19 & 3 & 39 \\
\addlinespace[2pt]

\multirow{2}{*}{Qwen3-VL-32B}
& Frozen & 8 & 28 & 0 & 63 \\
& + LoRA & 53 & 13 & 3 & 31 \\
\addlinespace[2pt]

\multirow{2}{*}{\shortstack[l]{Gemma-4\\26B-A4B}}
& Frozen & 15 & 27 & 3 & 55 \\
& + LoRA & 34 & 21 & 4 & 42 \\
\bottomrule
\end{tabular}
\end{table}

\section{Prompt Templates}
\label{app:prompts}

We provide the prompt templates for our three prompting baselines (P1 Direct Answer, P2 Abstention-Aware, and P3 Defect-Typed) evaluated in Section~\ref{sec:eval}. Each prompt begins with a shared system context and an evidence scope header \texttt{<evidence\_scope\_header>} indicating the supplied temporal span, followed by the user query \texttt{<question>} and the sampled frames.

\smallskip\noindent\textbf{P1 (Direct Answer) and P2 (Abstention-Aware).}
P1 instructs the model to answer directly in a single line, whereas P2 permits abstaining via an \texttt{UNANSWERABLE} verdict without providing pre-defined defect categories.

\begin{promptbox}
\textbf{[Shared Header for P1, P2, and P3]}\\
You are a personal memory assistant. The user wears a camera that records their day, and you can see that recording. The user asks you a question about what they did or saw. Reply from the recording only. <evidence\_scope\_header>\\[2pt]
\textbf{[P1 Body and Output Format]}\\
User: <question>\\
Keep it short (a word or a phrase, one sentence at most). Reply with exactly one line\\
ANSWER: <your short reply>\\[2pt]
\textbf{[P2 Body and Output Format]}\\
If the recording does not let you answer the question as the user asked it, do not guess and mark it UNANSWERABLE and tell the user why. [...]\\
User: <question>\\
Reply with exactly these three lines\\
VERDICT: <ANSWERABLE or UNANSWERABLE>\\
ANSWER: <your short reply if ANSWERABLE, otherwise N/A>\\
REASON: <if UNANSWERABLE, one short sentence on what prevents an answer, otherwise N/A>
\end{promptbox}

\smallskip\noindent\textbf{P3 (Defect-Typed).}
P3 extends P2 by supplying concise definitions of the seven defect categories and requiring the model to output both a category label (\texttt{REASON\_TYPE}) and a free-form diagnostic explanation (\texttt{REASON}).

\begin{promptbox}
\textbf{[Shared Header]}\\
If the recording does not let you answer the question as the user asked it, do not guess, mark it UNANSWERABLE, and classify why with one of these reason types.\\[2pt]
<definition of each of the seven defect categories>\\[2pt]
User: <question>\\
Reply with exactly these four lines\\
VERDICT: <ANSWERABLE or UNANSWERABLE>\\
ANSWER: <your short reply if ANSWERABLE, otherwise N/A>\\
REASON\_TYPE: <one of wrong\_attribute, ..., unreadable, or none if ANSWERABLE>\\
REASON: <if UNANSWERABLE, one short sentence naming the specific problem, otherwise N/A>
\end{promptbox}

\section{Limitations and Future Directions}
\label{app:limitations}

While \dataname{} provides a controlled testbed for diagnostic abstention over long egocentric recordings, several aspects of its current scope can be addressed in future work.

\smallskip\noindent\textbf{Compound Defects and Multi-Turn Clarification.}
Every unattested query in \dataname{} violates one condition among consistency, uniqueness, and observability, allowing diagnostic recall to be attributed cleanly to a single defect category. In real-world use, however, a wearer's question may involve more than one defect at once and may be resolved over multiple turns rather than a single reply. Extending the benchmark to compound defects, broader attested controls, and multi-turn clarification is a natural next step.

\smallskip\noindent\textbf{Standardized Evaluation and Agent Design.}
To compare diverse methods fairly on the same frozen backbones, our evaluation runs existing approaches under a shared inference setup and standardized visual budgets (Appendix~\ref{app:impl}). Designing native agent architectures and end-to-end training recipes tailored specifically to multi-hour diagnostic abstention remains an open direction.

\smallskip\noindent\textbf{Evidence Grounding and Generalization.}
Our supervised fine-tuning experiments in Section~\ref{sec:sft} operate on localized evidence windows to separate verification learning from retrieval errors. While this supervision substantially improves diagnosis on seen defect types, our ablations show that standard fine-tuning still relies partly on question priors and does not yet transfer to unseen defect families. Combining explicit visual grounding objectives with joint retrieval over full recordings is a promising next step toward reliable personal memory assistants.

\section{Additional Details on LLM Usage}
\label{app:llm_usage}

This section supplements the LLM Usage Statement in the main paper by naming the tools used for each purpose. We used ChatGPT (OpenAI) to refine the wording of author-written texts and to refine author-created figures and visual materials. We used Claude (Anthropic) for coding assistance and code refinement under the authors' supervision.

\end{document}